\documentclass{article}
\usepackage[preprint]{tmlr}

\usepackage{microtype}
\usepackage{amsmath,amssymb,amsthm,mathtools}
\usepackage{booktabs,tabularx,array}
\usepackage{graphicx,float,placeins,needspace}
\usepackage[font=small,labelfont=bf,skip=6pt]{caption}
\usepackage{enumitem,xspace}
\usepackage{pifont}
\usepackage{comment}
\usepackage{xcolor}
\usepackage[hidelinks]{hyperref}

\newcommand{\cmark}{\ding{51}}
\newcommand{\xmark}{\ding{55}}

\newtheorem{proposition}{Proposition}
\newtheorem{assumption}{Assumption}

\newcommand{\Pp}{\mathbb P}

\newcommand{\Acal}{\mathcal A}
\newcommand{\Bcal}{\mathcal B}
\newcommand{\FPR}{\operatorname{FPR}}
\newcommand{\TPR}{\operatorname{TPR}}
\newcommand{\armor}{\textnormal{\textsc{ARMOR}}\xspace}
\newcommand{\averse}{\textnormal{\textsc{AVERSE}}\xspace}
\newcommand{\dofr}{\textnormal{dof1$\sim$3}\xspace}

\title{Adversarially Robust Failure Monitoring\\
for Vision--Language--Action Policies}

\author{
Amirmohammad Farzaneh \qquad Osvaldo Simeone \\
Institute for Intelligent Networked Systems (INSI) \\
Northeastern University London \\
London, UK \\
\texttt{\{a.farzaneh,o.simeone\}@nulondon.ac.uk}
}

\begin{document}
\maketitle

\begin{abstract}
Vision--language--action (VLA) policies map camera images and
natural-language instructions to robot actions, enabling a single model to
perform a wide range of manipulation tasks. Runtime failure monitors are needed to promptly detect executions that are likely to be unsuccessful without
repeatedly interrupting successful ones. Existing monitors, such as SAFE,
control the probability of a false alarm via conformal calibration, assuming
that successful calibration and test rollouts are exchangeable. However, this
guarantee may not hold under inference-time adversarial attacks to the VLA, which indirectly modify
the inputs of the failure detector. Furthermore, conformal calibration
requires a sufficiently large number of successful calibration rollouts,
which may be costly to collect for robotic rollouts. In this work, we introduce two complementary
monitoring schemes that address these limitations. The first,
\armor, calibrates the alarm threshold on certified upper bounds of the
rollout scores, guaranteeing false-alarm control for all perturbations within
a declared budget, which can be calibrated from data so as to cover the
direct effect of attacks on the VLA with high probability. The second, \averse, accumulates likelihood-ratio evidence
against a family of models. Unlike \armor, \averse controls the probability of false alarm without requiring exchangeable calibration data, as long as the
true distribution of successful scores under the given attack belongs to the assumed family. Experiments on
the LIBERO simulator with OpenVLA under the known, non-adaptive patch attacks
of \citet{wang2025vlaattacks} demonstrate that the empirical false-alarm rate
of SAFE exceeds its nominal level on five of the six attacks, while \armor
and \averse keep it below the nominal level on all of them. Furthermore,
\averse is shown to detect failures without requiring held-out calibration
data, in a regime in which conformal thresholds of SAFE and \armor are
infinite.
\end{abstract}

\section{Introduction}
\label{sec:introduction}

Vision--language--action (VLA) policies map camera images and
natural-language instructions to robot actions. Models such as RT-2
\citep{zitkovich2023rt2}, OpenVLA \citep{kim2025openvla}, and $\pi_0$
\citep{black2024pi0} enable a single policy to perform a wide range of
manipulation tasks. An execution of a VLA may fail because of unfamiliar
objects, difficult initial conditions, or errors that accumulate during
control \citep{ross2011reduction,xu2025faildetect,gu2025safe}. Furthermore, inference-time adversarial attacks, such as visual
patches and instruction perturbations, can redirect the actions of the policy
and cause the task to fail
\citep{wang2025vlaattacks,yan2025vlafool,lu2026upa}. To address these
issues, runtime failure monitors aim to detect failures during the execution,
and to promptly request an intervention when a failure is detected
\citep{agia2025sentinel,gu2025safe}.

\begin{figure}[t]
  \centering
  \includegraphics[width=\linewidth]{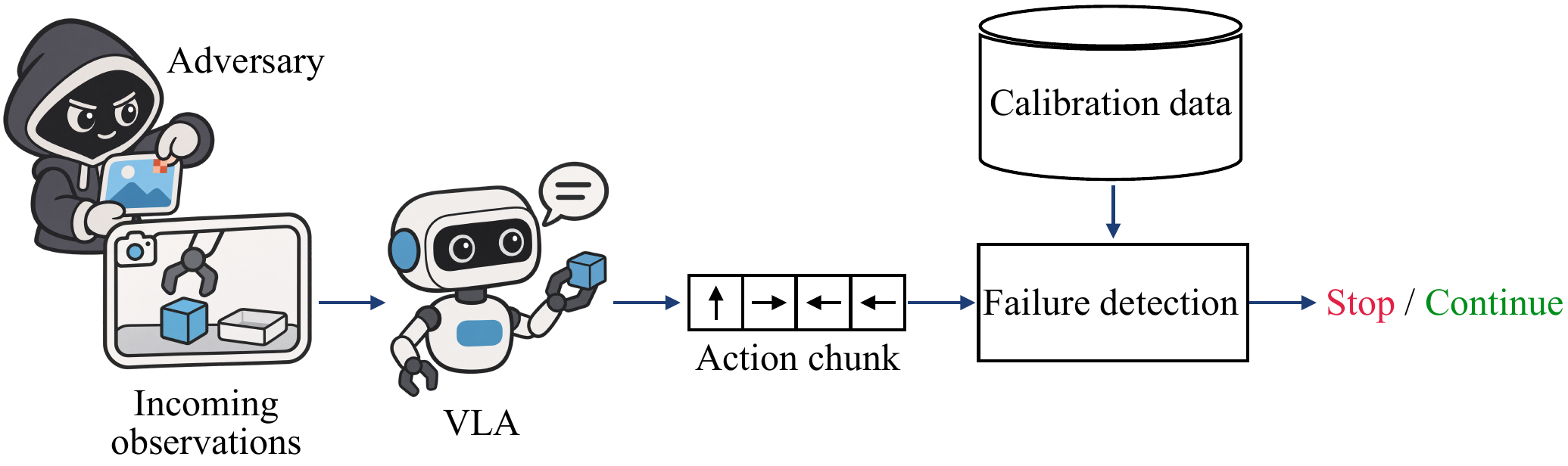}
  \caption{Failure monitoring during the execution of a VLA policy. At each
    replanning round, the policy receives an observation, which may be
    perturbed by an adversary, and produces an action chunk. A failure
    detector uses the information available about the execution to decide
    whether to continue or to raise an alarm. \armor uses successful
    calibration rollouts to set a threshold that accounts for certified
    perturbation bounds, while \averse sets its alarm threshold
    analytically, given a family of models for the scores of successful
    executions.}
  \label{fig:framework}
\end{figure}

As illustrated in Fig.~\ref{fig:framework}, at each replanning round, a
failure monitor uses the information available about the ongoing execution
to decide whether to continue or to raise an alarm. A useful monitor must not
only raise alarms on failed executions, but must also avoid stopping
executions that would have succeeded. SAFE \citep{gu2025safe} addresses this
requirement by calibrating a threshold on a running failure score
computed from the internal features of the VLA using conformal prediction
\citep{vovk2005algorithmic,angelopoulos2023gentle}. Under the assumption that
successful calibration rollouts and successful test rollouts are
exchangeable, SAFE guarantees that the probability of raising \emph{any}
false alarm during a successful test rollout is no larger than a
user-specified level $\alpha$ \citep{diquigiovanni2024band}.

In practice, the guarantee provided by SAFE is subject to two important
limitations, both of which are illustrated in Fig.~\ref{fig:framework}.
First, the guarantee may not hold under adversarial attacks to the VLA at test time, since these cause a distribution shift between calibration and testing. Second, conformal prediction requires a sufficiently large set of successful calibration
rollouts for calibration. With very few such rollouts, the calibrated monitor cannot raise any alarm.

\paragraph{Main Contributions:}
This work addresses the problem of reliable failure monitoring for VLA
policies under adversarial perturbations and scarce calibration data. To this
end, we introduce two complementary monitoring schemes, which can be applied
to the scores of any existing failure detector
\citep{gu2025safe,agia2025sentinel,xu2025faildetect,romer2025fiper} without
modifying the
underlying VLA (see Table \ref{tab:comparison} for a summary).
\begin{itemize}[leftmargin=*,itemsep=2pt]
  \item \textbf{Adversarially robust monitoring of rollouts (\armor):}
    Unlike SAFE, \armor calibrates the alarm threshold on certified
    worst-case scores, rather than on nominal scores. Following robust
    conformal prediction principles
    \citep{gendler2022robustcp,yan2024rscpplus,jeary2024vrcp}, this provides
    false-alarm guarantees that hold for any attack that does not increase
    the scores of successful executions beyond their certified bounds.
    Furthermore, we show how to calibrate the declared perturbation set from
    clean rollouts, so that it covers the direct effect of attacks on the VLA
    with high probability.
  \item \textbf{Adversarially valid evidence-based rollout score evaluator
    (\averse):} Following the principle of universal inference
    \citep{wasserman2020universal,ramdas2023savi}, \averse compares the
    likelihood assigned to the observed scores by a predictive failure model
    with the largest likelihood assigned by a family of models for successful
    executions. Unlike SAFE and \armor, this requires no held-out
    calibration data. \averse provides false alarm guarantees under the assumption that the true distribution
    of the scores of successful executions under the given class of attacks belongs
    to the specified family.
  \item \textbf{Experimental results:} Through experiments on the LIBERO
    simulator \citep{liu2023libero} with OpenVLA, we show that, under the
    adversarial patch attacks of \citet{wang2025vlaattacks}, the false
    positive rate
    (FPR) of SAFE exceeds its nominal level $\alpha=0.10$ on five of the six
    attacks, reaching $0.276$. In contrast, \armor and \averse satisfy the FPR
    requirement on all six attacks, at the cost of a reduced detection power. Furthermore, \averse is seen to detect failures
    even when the number of calibration rollouts is too small for SAFE and
    \armor to produce a finite threshold. Additional experiments on
    real-robot data collected by \citet{gu2025safe} on WidowX
    \citep{walke2023bridgedata} and Franka \citep{haddadin2022franka}
    robots are reported in the appendices.
\end{itemize}

\begin{table}[t]
\centering
\caption{Properties of SAFE, \armor, and \averse. ``Robust to attacks'' refers
  to false-alarm control under a given class of attacks, and holds under the
  assumption listed in the last row, which must be met by the chosen score,
  perturbation set, and model family. The row ``No held-out calibration data''
  refers to data used to set the alarm threshold; \averse still requires
  rollouts to fit its success and failure models.}
\label{tab:comparison}
\small
\begin{tabular}{lccc}
  \toprule
                              & SAFE & \armor & \averse \\
  \midrule
  Robust to attacks                 & \xmark & \cmark & \cmark \\
  No held-out calibration data      & \xmark & \xmark & \cmark \\
  No parametric success model       & \cmark & \cmark & \xmark \\
  Assumption for FPR guarantee      & exchangeability & Assumption~\ref{ass:reference} & condition~\eqref{eq:membership} \\
  \bottomrule
\end{tabular}
\end{table}

The rest of this paper is organized as follows. In
Sec.~\ref{sec:problem}, we formalize the problem of rollout-level
false-alarm control for VLA failure monitoring under adversarial
perturbations. Sec.~\ref{sec:armor} reviews conformal failure monitoring and
introduces \armor, while Sec.~\ref{sec:averse} presents \averse.
Sec.~\ref{sec:related} positions our contributions with respect to prior
work. Sec.~\ref{sec:experiments} reports experimental results on LIBERO, and
Sec.~\ref{sec:limitations} discusses the limitations of the proposed
methods. Finally, Sec.~\ref{sec:conclusion} concludes the paper, while the
appendices collect proofs, implementation details, and additional
experiments.

\section{Problem Definition}
\label{sec:problem}

As illustrated in Fig.~\ref{fig:framework}, we consider a frozen VLA policy
executing a manipulation task, together with a runtime monitor that decides
at each replanning round whether to raise an alarm signaling that the task is likely to fail.

\paragraph{Execution:}
The VLA executes a task over a sequence of replanning rounds
$t=1,2,\ldots$ At each round $t$, the VLA receives an observation $o_t$ consisting
of camera images, the language instruction, and possibly the state of the
robot. It then predicts a chunk of $H$ actions, executes the first
$H'\leq H$ of them, and replans. We denote as $\tau$ a given rollout, as $N(\tau)\leq N_{\max}$ the corresponding
number of rounds, and as $Y\in\{0,1\}$ the outcome, with $Y=0$ for success
and $Y=1$ for failure. The outcome $Y$ refers to an execution until the end of the current task without any
intervention by the monitor.

\paragraph{Failure scores:}
At each round $t$, the VLA computes an internal feature vector
\begin{equation}
  u_t=g(o_t)\in\mathbb R^d
  \label{eq:features}
\end{equation}
from the current observation $o_t$, where the feature map $g$ consists of
the layers of the VLA up to a given hidden layer. Following SAFE
\citep{gu2025safe}, a frozen failure detector, which we refer to as the
\emph{probe}, maps the features observed up to round $t$ to the per-step
failure score
\begin{equation}
  X_t=h(u_{1:t})=\sigma\bigl(f(u_{1:t})\bigr)\in[0,1],
  \label{eq:probe}
\end{equation}
where $f$ is a small neural network that outputs the logit $z_t=f(u_{1:t})$,
and $\sigma$ denotes the sigmoid function. For instance, in SAFE, $f$ is
either a multilayer perceptron (MLP) applied to the current features $u_t$, in
which case we write $X_t=h(u_t)$, or a long short-term memory (LSTM) network
applied to the sequence $u_{1:t}=(u_1,\ldots,u_t)$. We make no
assumption that the scores $X_1,X_2,\ldots$ are independent, identically
distributed, or stationary over the rollout. All the monitors studied in this
paper operate on the scores produced by the same frozen detector, and they
differ only in how they process these scores to decide when to raise an
alarm. A monitor raises an alarm at a stopping time $T$, i.e., at a round
that depends only on the scores observed up to that round, with $T=\infty$
indicating that no alarm is raised.

\paragraph{Adversarial perturbations:}
An adversary may perturb the execution at inference time. We distinguish two
classes of attacks, according to the inputs that they modify.
\begin{itemize}[leftmargin=*,itemsep=2pt]
  \item \textbf{Attacks on the VLA:} The adversary modifies the inputs of the
    policy, replacing each observation $o_t$ with a perturbed observation
    $\tilde o_t=a_t(o_t)$. Examples include adversarial patches pasted onto
    the camera image \citep{wang2025vlaattacks}, perturbations of the
    language instruction \citep{yan2025vlafool}, and universal perturbations
    of the inputs of the policy \citep{lu2026upa}, all of which aim to make
    the policy fail its task. Such attacks affect the failure scores in two
    ways. First, they directly change the features read by the probe, which
    become $\tilde u_t=g(\tilde o_t)$ in place of $u_t=g(o_t)$ in
    \eqref{eq:features}. Second, they change the actions of the policy, and
    hence the future observations, the length of the execution, and its
    outcome. As a result, they may increase the failure scores even on
    executions that remain successful.
  \item \textbf{Attacks on the monitor:} The adversary corrupts the features
    read by the probe, replacing $u_t$ with $\tilde u_t=u_t+\delta_t$,
    without affecting the inputs of the policy. Hence, the execution and its
    outcome are unchanged, and only the failure scores are modified. While
    less practical than attacks on the VLA, this class of attacks serves as a
    worst-case reference, since the adversary directly controls the inputs of
    the detector, and the size of the perturbation can be measured exactly.
\end{itemize}
In both cases, we denote as $a$ the perturbation rule applied by the
adversary, and as $\tau^a$ and $Y^a$ the resulting execution and outcome. The
class of perturbation rules against which the monitor should be protected is
denoted as $\Acal$.

\paragraph{Objective:}
For a perturbation rule $a$, the \emph{false positive rate} (FPR) is the
probability of raising an alarm during a successful execution, i.e.,
\begin{equation}
  \FPR(a)=\Pp_a\bigl(T\leq N(\tau^a)\mid Y^a=0\bigr),
  \label{eq:fpr}
\end{equation}
where $N(\tau^a)$ is the number of rounds of the attacked execution, so that
the event $T\leq N(\tau^a)$ indicates that an alarm is raised before the
execution ends, and $\Pp_a$ denotes the probability under the perturbation
rule $a$, which is taken over the randomness of the execution, e.g., of its
initial conditions, and over that of the data used to calibrate the monitor.
Moreover, the \emph{true positive rate} (TPR) is the probability of raising an
alarm during a failed execution, i.e.,
\begin{equation}
  \TPR(a)=\Pp_a\bigl(T\leq N(\tau^a)\mid Y^a=1\bigr).
  \label{eq:tpr}
\end{equation}
Our goal is to guarantee the condition
\begin{equation}
  \FPR(a)\leq\alpha\quad\text{for all }a\in\Acal
  \label{eq:requirement}
\end{equation}
where $\alpha\in(0,1)$ is a user-specified level, while detecting as many
failures as possible, i.e., maximizing the TPR~\eqref{eq:tpr}.

In this
paper, we evaluate the monitors in terms of their FPR and TPR. We adopt
definition~\eqref{eq:fpr} in line with existing conformal monitors such as
SAFE~\citep{gu2025safe}, which reflects the view that an alarm during a
successful execution, attacked or not, is a cost to the operator because it
interrupts an otherwise useful rollout. In deployments where the operator
instead wishes to be alerted to the presence of an attack, regardless of the
rollout outcome, alarms on attacked-but-successful executions would not be
counted as false positives.

\paragraph{Data:}
We assume the availability of three non-overlapping sets of rollouts.
\begin{enumerate}[label=\arabic*),leftmargin=*,itemsep=2pt]
  \item \textbf{Training rollouts:} These are used to fit the probe, as well
    as any sequence model and score-normalization function required by the
    monitor. All these choices are frozen before calibration.
  \item \textbf{Calibration rollouts:} These are clean successful rollouts
    that may be used to calibrate the monitor, e.g., to set its alarm
    threshold or, for \armor, its perturbation budget
    (Sec.~\ref{sec:certificate}).
  \item \textbf{Test rollouts:} These are held out from all the previous
    steps, and they are used to estimate the FPR~\eqref{eq:fpr} and the
    TPR~\eqref{eq:tpr}.
\end{enumerate}

\section{Adversarially Robust Conformal Monitoring}
\label{sec:armor}

In this section, we first review conformal failure monitoring, as
implemented by SAFE \citep{gu2025safe}, in Sec.~\ref{sec:conformal}. Then, we
introduce \armor in Sec.~\ref{sec:armor-method}. Finally, in
Sec.~\ref{sec:certificate}, we describe how to choose the perturbation set of
\armor, both for attacks on the monitor and for attacks on the VLA.

\subsection{SAFE}
\label{sec:conformal}

Given the per-step scores $X_1,\ldots,X_{N(\tau)}$, SAFE \citep{gu2025safe} tracks
a causal running failure statistic $\rho_t(\tau)$, which depends only on the
scores observed up to round $t$. An example is given by
\begin{equation}
  \rho_t(\tau)=\frac{\sum_{j\leq t}X_j-\mu_t}{w_t},
  \label{eq:running-score}
\end{equation}
where hyperparameters $\mu_t$ and $w_t>0$, which center
and scale the cumulative score, are frozen functions of the round $t$. Other choices of running failure statistics include, e.g., the per-step
score $X_t$ itself or a moving average of the most recent scores. Define the
maximum of the statistic over the $N(\tau)$ rounds of rollout $\tau$ as
\begin{equation}
  R(\tau)=\max_{t\leq N(\tau)}\rho_t(\tau),
  \label{eq:rollout-score}
\end{equation}
and the first round at which the statistic exceeds a threshold $q$ as
\begin{equation}
  T_q=\inf\{t:\rho_t(\tau)>q\}.
  \label{eq:rollout-statistic}
\end{equation}

By construction, an alarm is raised during the execution if and only if the condition
$R(\tau)>q$ holds. Based on this observation, SAFE reduces sequential
monitoring to the problem of thresholding a single score per rollout, in a
manner similar to conformal prediction methods for functional data
\citep{diquigiovanni2024band}, runtime verification \citep{zhao2023robust},
and sequence forecasting \citep{zecchin2024forking}. Given $n$ successful
calibration rollouts $\tau_1,\ldots,\tau_n$ with scores
$R(\tau_1),\ldots,R(\tau_n)$, SAFE sets the threshold as the $k_\alpha$-th smallest
calibration score, i.e.,
\begin{equation}
  q_\alpha=R_{(k_\alpha)},\qquad\text{with}\qquad
  k_\alpha=\lceil(n+1)(1-\alpha)\rceil,
  \label{eq:cp-quantile}
\end{equation}
where $R_{(k)}$ denotes the $k$-th smallest calibration score, and we set
$q_\alpha=\infty$ if $k_\alpha>n$. A finite threshold requires
$n\geq\lceil 1/\alpha\rceil-1$ calibration rollouts, e.g., $n\geq 9$ for
$\alpha=0.10$ and $n\geq19$ for $\alpha=0.05$.

If the successful calibration and test
rollouts are exchangeable, the monitor $T_{q_\alpha}$ guarantees the
requirement $\FPR\leq\alpha$ \citep{angelopoulos2023gentle}. However, if the inputs of the detector are perturbed at
test time, the scores of successful test rollouts are no longer exchangeable
with the calibration scores, and the guarantee does not hold in general.

\subsection{\texorpdfstring{\armor}{ARMOR}}
\label{sec:armor-method}

\armor modifies SAFE by replacing each calibration score $R(\tau_i)$
in~\eqref{eq:cp-quantile} with a certified upper bound on the score that
the adversary could produce by perturbing the features read by the probe.
To elaborate, write $u^0_{1:N}=(u^0_1,\ldots,u^0_N)$ for the feature
sequence~\eqref{eq:features} on a reference rollout $\tau^0$, and let
$\Bcal(\tau^0)$ denote the \emph{protected perturbation set}: the set of
feature sequences that the adversary can produce by perturbing
$u^0_{1:N}$ within a maximum allowed per-round budget. For example, the set $\Bcal(\tau^0)$ may be an
$\ell_\infty$ ball around $u^0_{1:N}$ at every round~\citep{madry2018}.
Given a clean rollout $\tau^0$, \armor computes an
upper bound $\overline R(\tau^0)$ on the largest score attainable with
features in the perturbation set, i.e.,
\begin{equation}
  \overline R(\tau^0)\geq
  \sup_{u\in\Bcal(\tau^0)}R(u),
  \label{eq:robust-score}
\end{equation}
where $R(u)$ denotes the rollout statistic~\eqref{eq:rollout-statistic}
evaluated on the feature sequence $u$.
A method to compute the bound~\eqref{eq:robust-score} in practice is
described in Sec.~\ref{sec:certificate}. Following robust conformal
prediction~\citep{gendler2022robustcp,yan2024rscpplus,ghosh2023prcp,jeary2024vrcp,teng2023featurecp},
\armor then sets the threshold in the stopping
rule~\eqref{eq:rollout-statistic} as the $k_\alpha$-th smallest certified
upper bound among the $n$ calibration rollouts, i.e.,
\begin{equation}
  q^{\mathrm{rob}}_\alpha=\overline R_{(k_\alpha)},
  \label{eq:armor-threshold}
\end{equation}
with $k_\alpha$ defined in~\eqref{eq:cp-quantile}. At deployment, \armor
compares the running statistic $\rho_t$
in~\eqref{eq:running-score} with the robust
threshold~\eqref{eq:armor-threshold}, raising an alarm at the first round
$t$ at which the inequality $\rho_t(\tau^a)>q^{\mathrm{rob}}_\alpha$ holds,
or, equivalently, whenever $R(\tau^a)>q^{\mathrm{rob}}_\alpha$.

As discussed, \armor calibrates the threshold $q^{\mathrm{rob}}_\alpha$ on the certified
scores $\overline R(\tau_i)$ of the clean calibration rollouts. By the
construction in~\eqref{eq:robust-score}, each quantity $\overline R(\tau_i)$
upper-bounds the score of every feature sequence in the perturbation set
$\Bcal(\tau_i)$. The guarantee therefore extends from the calibration
rollouts to an attacked execution whenever its feature sequence can be
viewed as a perturbation of the feature sequence of a clean successful
rollout. We
formalize this assumption as follows.

\begin{assumption}[Successful-reference coverage]
\label{ass:reference}
Under the perturbation rule $a$, the feature sequence $u^a_{1:N}$ read by
the probe on the successful attacked rollout lies in the protected
perturbation set $\Bcal(\tau^0)$ for a clean successful reference rollout
$\tau^0$ exchangeable with the calibration rollouts $\tau_1,\ldots,\tau_n$.
\end{assumption}

Assumption~\ref{ass:reference} is the feature-sequence counterpart of the
standard assumption underlying robust split conformal
prediction~\citep{gendler2022robustcp,yan2024rscpplus,jeary2024vrcp}. Note that the scores of failed attacked
executions are not constrained. This perturbation-set premise is also used
in probabilistically robust conformal prediction~\citep{ghosh2023prcp} and
in feature conformal prediction~\citep{teng2023featurecp}.

Under Assumption~\ref{ass:reference} and the exchangeability of the
calibration rollouts, \armor
controls the false-alarm rate as follows.

\begin{proposition}[Robust rollout false-alarm control]
\label{prop:armor}
Suppose that Assumption~\ref{ass:reference} holds, and that the score, the
perturbation set, and the certification map are fixed independently of the
calibration data. Then \armor satisfies the requirement $\FPR(a)\leq\alpha$, where the
probability in~\eqref{eq:fpr} is taken jointly over the calibration and
test rollouts.
\end{proposition}

A proof of Proposition~\ref{prop:armor} is given in
Appendix~\ref{app:proofs}. We emphasize that the guarantee is marginal over the calibration
rollouts: it bounds the probability of raising an alarm during a successful
attacked execution when averaged over fresh draws of both the calibration
set and the test rollout. It does not bound the false-alarm rate
conditional on a particular calibration draw, which may exceed $\alpha$ for
unlucky draws~\citep{vovk2012conditional}.

\subsection{Perturbation Set for Monitor Attacks}
\label{sec:certificate}

Assumption~\ref{ass:reference} links the guarantee of
Proposition~\ref{prop:armor} to the choice of the protected perturbation set. In this
section, we describe perturbation for direct attacks on the monitor, while attacks on the VLA input are covered in Sec.~\ref{sec:vla-budget}.

Let $u_{1:N}$ be the features~\eqref{eq:features} used as input by the probe during a rollout $\tau^0$ with
$N=N(\tau^0)$ rounds. A perturbation set contains all the
rollouts whose features are obtained by perturbing those under $\tau^0$ within a budget $\varepsilon\geq0$ at every round, i.e.,
\begin{equation}
  \Bcal_\varepsilon(\tau^0)=\bigl\{(u_t+\delta_t)_{t\leq N}:
    \delta_t\in\Delta_\varepsilon\text{ for all }t\leq N\bigr\},
  \label{eq:feature-set}
\end{equation}
where $\Delta_\varepsilon\subset\mathbb R^d$ is the set of perturbations
tolerated at each round. Examples include the $\ell_\infty$ ball
$\Delta_\varepsilon=\{\delta:\|\delta\|_\infty\leq\varepsilon\}$
\citep{madry2018}, and the directional set
$\Delta_\varepsilon=\{\lambda v:0\leq\lambda\leq\varepsilon\}$, which only
contains shifts along a fixed direction $v\in\mathbb R^d$, as used by
signed linear relaxations in neural network
verification~\citep{zhang2018crown}.

For a probe applied
to the current features, i.e., $X_t=h(u_t)$ in~\eqref{eq:probe}, a certified
score satisfying~\eqref{eq:robust-score} is obtained by replacing each
per-step score in the running statistic~\eqref{eq:running-score} with an upper
bound
\begin{equation}
  r_t^+(\varepsilon)\geq\sup_{\delta_t\in\Delta_\varepsilon}h(u_t+\delta_t),
  \label{eq:local-bound}
\end{equation}
which yields the certified score $\overline
R_\varepsilon(\tau^0)$ in~\eqref{eq:robust-score} as
\begin{equation}
  \overline R_\varepsilon(\tau^0)=\max_{t\leq N}
    \frac{\sum_{j\leq t}r_j^+(\varepsilon)-\mu_t}{w_t}.
  \label{eq:ibp-bound}
\end{equation}
In fact, since the statistic~\eqref{eq:running-score} is nondecreasing in
each per-step score, the bound~\eqref{eq:ibp-bound} is no smaller than the
score of any rollout in $\Bcal_\varepsilon(\tau^0)$. The per-step
bound~\eqref{eq:local-bound} can be computed using any sound neural network
verification method, such as interval bound propagation (IBP)
\citep{mirman2018abstract,gowal2018ibp} or linear relaxations
\citep{zhang2018crown}, and it is exact for a linear probe. The IBP formulas
used in this paper, for both the $\ell_\infty$ ball and the directional set,
are given in Appendix~\ref{app:certificate}.

\subsection{Perturbation Set for VLA Attacks}
\label{sec:vla-budget}

An attack on the VLA replaces each input observation $o_t$ with
$a_t(o_t)$, and therefore induces a feature perturbation for the probe equal to
\begin{equation}
  \delta^a_t \;=\; g(a_t(o_t)) - g(o_t),
  \qquad t\leq N,
  \label{eq:induced-feature-perturbation}
\end{equation}
at every round, with $g$ the feature map~\eqref{eq:features}. A
feature-space perturbation set $\Bcal_\varepsilon(\tau^0)$ therefore
contains the attacked feature sequence $u^a_{1:N}$ as required by
Assumption~\ref{ass:reference} whenever the budget $\varepsilon$ is chosen
so that the inclusion $\delta^a_t\in\Delta_\varepsilon$ holds at every round. We describe below two routes for ensuring this condition:
input-space certification through the VLA with LiRPA
(Sec.~\ref{sec:lirpa}), and data-driven calibration from clean rollouts
(Sec.~\ref{sec:budget-cal}).

\subsubsection{Input-space certification via LiRPA}
\label{sec:lirpa}

LiRPA \citep{xu2020autolirpa} offers a sound way to translate an input-space attack
budget into the feature-space budget $\varepsilon$ required by
Assumption~\ref{ass:reference}, as follows. Consider an attack confined to a patch region $P$ of the camera image,
i.e., a fixed set of pixel locations. The attacker perturbs the pixels in
$P$ by at most $r$ in the $\ell_\infty$ norm. Writing $o_t^\delta$ for the
observation obtained from $o_t$ by setting
$(o_t^\delta)_p=(o_t)_p+\delta_p$ for $p\in P$ and $(o_t^\delta)_p=(o_t)_p$
for $p\notin P$, the attacker's input class at round $t$ is
\begin{equation}
  \bigl\{o_t^\delta\,:\,\delta\in\mathbb R^{|P|},\,
    \|\delta\|_\infty\leq r\bigr\}.
\end{equation}
Let $v\in\mathbb R^d$ be the direction of the feature-space perturbation
set $\Delta_\varepsilon$ introduced in Sec.~\ref{sec:certificate}.
Specialized to the feature map $g$ and the direction $v$, LiRPA returns
coefficients $\Lambda(o_t)\in\mathbb R^{|P|}$, which depend on the policy
weights and on $o_t$ but not on $\delta$, such that for every
$\delta\in\mathbb R^{|P|}$ with $\|\delta\|_\infty\leq r$,
\begin{equation}
  \bigl\langle g(o_t^\delta)-g(o_t),\,v\bigr\rangle
    \;\leq\;\|\Lambda^+(o_t)\|_1\cdot r,
    \qquad
    \Lambda^+(o_t)=\max\bigl(\Lambda(o_t),\,0\bigr),
  \label{eq:lirpa-bound}
\end{equation}
componentwise. The left-hand side is the signed component of the induced
feature perturbation along $v$ when the input is perturbed from $o_t$ to
$o_t^\delta$. The right-hand side gives a uniform upper bound on this
component over all patches within the input budget $r$. Choosing
\begin{equation}
  \varepsilon(r)\;=\;\max_{t\leq N}\|\Lambda^+(o_t)\|_1\cdot r
  \label{eq:eps-lirpa}
\end{equation}
secures $\langle g(o_t^\delta)-g(o_t),v\rangle\leq\varepsilon(r)$ at every
round and every admissible $\delta$.

Equation~\eqref{eq:eps-lirpa}
therefore provides a sound translation of a declared input-space attack
budget $r$ into a feature-space budget $\varepsilon(r)$. The resulting
budget is determined by the policy weights, by the patch region $P$, and
by $r$; it bounds the per-observation effect of every patch within the
input class on the features used by the probe.

\subsubsection{Data-driven calibration from clean rollouts}
\label{sec:budget-cal}

When the attack class is specified by example rather than by an
input-space norm constraint, or when LiRPA is not applied to the
particular VLA at hand, the feature-space budget $\varepsilon$ can be
calibrated directly from clean rollouts, following the principle of
feature conformal prediction~\citep{teng2023featurecp}. The goal is to
choose $\varepsilon$ so that the set $\Bcal_\varepsilon(\tau^0)$ covers
the effect of the attacks on the score with high probability over clean
rollouts.

For a rollout $\tau$ with observations $o_{1:N}$, denote by $a\circ\tau$
the \emph{open-loop attacked rollout}, i.e., the rollout with features
$g(a_t(o_t))$ obtained by applying the attack to the observations of
$\tau$ without letting the policy react to it. The open-loop rollout
isolates the direct effect of the attack on the features from its effect
on the actions. We measure this direct effect via the
\emph{score-equivalent budget}
\begin{equation}
  E_\Acal(\tau)=\max_{a\in\Acal}\;
    \inf\bigl\{\varepsilon\geq0:R(a\circ\tau)\leq\overline R_\varepsilon(\tau)\bigr\},
  \label{eq:budget-score}
\end{equation}
i.e., the smallest budget whose certified score covers the score produced
by every attack in the class $\Acal$. The induced perturbation $\delta^a_t$
can lie outside $\Delta_\varepsilon$ for $\varepsilon=E_\Acal(\tau)$: the
score-equivalent budget constrains only the effect of the perturbation on
the score, not its geometric position relative to $\Delta_\varepsilon$. Given $m$ clean successful rollouts
$\tau'_1,\ldots,\tau'_m$, disjoint from the calibration rollouts used
in~\eqref{eq:armor-threshold}, we set the budget as
\begin{equation}
  \widehat\varepsilon_\gamma=E_{(\lceil(m+1)(1-\gamma)\rceil)},
  \label{eq:budget-calibration}
\end{equation}
where $E_{(k)}$ is the $k$-th smallest value among
$E_\Acal(\tau'_1),\ldots,E_\Acal(\tau'_m)$, and $\gamma\in(0,1)$ is a target
miscoverage level. This is a split conformal calibration step
\citep{vovk2005algorithmic,angelopoulos2023gentle}, in which the
score-equivalent budget plays the role of the nonconformity score, in a manner
similar to the calibration over random perturbations of
\citet{ghosh2023prcp}. Computing~\eqref{eq:budget-score} requires applying
the attacks offline to the recorded observations of clean rollouts; the
policy is not executed under attack. The class $\Acal$ may therefore
contain any attacks that can be simulated in this way, such as a set of
known adversarial patches.

The calibrated budget satisfies the following guarantee.

\begin{proposition}[Coverage of the direct effect of the attacks]
\label{prop:armor-vla}
Suppose that clean successful rollouts are independent and identically
distributed, that the score, the certification map, and the class $\Acal$ are
fixed independently of the rollouts $\tau'_1,\ldots,\tau'_m$, and that the
budget $\widehat\varepsilon_\gamma$ is computed as
in~\eqref{eq:budget-calibration}, with $m\geq(1-\gamma)/\gamma$. Then, for a
new clean successful rollout $\tau^0$, we have
\begin{equation}
  \Pp\bigl(R(a\circ\tau^0)\leq\overline R_{\widehat\varepsilon_\gamma}(\tau^0)
    \text{ for all }a\in\Acal\bigr)\geq1-\gamma.
  \label{eq:budget-coverage}
\end{equation}
\end{proposition}

A proof of Proposition~\ref{prop:armor-vla} can be found in
Appendix~\ref{app:proofs}. Proposition~\ref{prop:armor-vla} ensures that,
with probability at least $1-\gamma$, the calibrated set
$\Bcal_{\widehat\varepsilon_\gamma}$ covers the direct effect of every
attack in the class $\Acal$ on the score. Furthermore, since
$\widehat\varepsilon_\gamma$ is computed on rollouts that are disjoint from
the calibration rollouts, Proposition~\ref{prop:armor} applies with the
calibrated set conditionally on $\tau'_1,\ldots,\tau'_m$. Marginalising
over the budget-calibration rollouts, this conditional guarantee combines
with Proposition~\ref{prop:armor-vla} into a marginal false-alarm bound
of $\alpha+\gamma(1-\alpha)$: the parameter $\gamma$ controls the
contribution of the budget-calibration uncertainty to the overall
false-alarm rate, and taking $\gamma$ small keeps this contribution small.
An attack on the VLA also changes the actions of the policy, and hence
the trajectory followed by the execution, which the open-loop attacked
rollouts do not capture. Proposition~\ref{prop:armor-vla} therefore covers the direct effect
of the attack on the features but not this closed-loop reaction; verifying
the full coverage $u^a_{1:N}\in\Bcal(\tau^0)$ of
Assumption~\ref{ass:reference} on the closed-loop rollout is not feasible
without a clean reference drawn from the same joint distribution. Assumption~\ref{ass:reference} does however
imply that $R(\tau^a)$ conditional on $Y^a=0$ is stochastically dominated
by $\overline R(\tau^0)$, and this consequence can be assessed on data by
comparing the score distributions of successful attacked executions and of
the certified bounds of clean successful rollouts. Finally, while
Proposition~\ref{prop:armor-vla} concerns the attacks in the class
$\Acal$, the calibrated set also covers the direct effect of any attack
whose score-equivalent budget does not exceed $\widehat\varepsilon_\gamma$,
including attacks outside $\Acal$. Such coverage of new attacks is not
guaranteed, but it can be assessed by leaving attacks out of the class
used for calibration.

\section{\texorpdfstring{\averse}{AVERSE}: Monitoring via Sequential Likelihood Evidence}
\label{sec:averse}

In this section, we introduce \averse, which replaces the calibration of a
threshold on held-out rollouts with the accumulation of evidence. Following
the principle of universal inference
\citep{wasserman2020universal,ramdas2023savi}, at each round, \averse compares
how well the observed scores are explained by a model of the scores of failed
executions, and by the best model in a family of models of the scores of
successful executions. The resulting evidence is compared to a fixed
threshold, which depends only on the target level $\alpha$, and which yields
an anytime-valid guarantee on the FPR.

\subsection{Models of Failure and Success Scores}
\label{sec:averse-models}

\averse splits the training rollouts according to their outcome. The
successful training rollouts are used to fit a family of models of the scores
of successful executions, which forms the denominator of the evidence, while
the failed training rollouts are used to fit a model of the scores of failed
executions, which forms its numerator. Throughout, we write
$X_{1:t}=(X_1,\ldots,X_t)$ for the scores observed up to round $t$, and
$X_{<j}=X_{1:j-1}$ for the scores observed before round $j$, with $X_{<1}$
empty.

\paragraph{Success model:}
The scores of successful executions are described by a family of sequential
models
\begin{equation}
  \mathcal P_0=\{P_{\phi,\theta}:\theta\in\Theta_0\},\qquad\text{with}\qquad
  p_{\phi,\theta}(x_{1:t})=
    \prod_{j=1}^t p_{\phi,\theta}(x_j\mid x_{<j}),
  \label{eq:null-family}
\end{equation}
where the base parameter $\phi$ is fitted on the successful training rollouts
and then frozen, while the adaptation parameter $\theta\in\Theta_0$ is unknown,
and it accounts for differences between the training rollouts and the
executions at test time, e.g., due to an attack. The adaptation parameter
$\theta$ is a single parameter for the entire execution, shared across the
rounds: each member of the family~\eqref{eq:null-family} describes the
joint distribution of the whole sequence of scores of a successful
execution. As we
will see in Sec.~\ref{sec:averse-evidence}, what changes over time is the
value of $\theta$ that best explains the scores observed so far.

For example, a Gaussian autoregressive (AR) model of order one fits on the
successful training rollouts the base model
$X_j\mid X_{<j}\sim\mathcal N(\mu_\phi(X_{j-1}),\sigma_\phi^2)$, with
conditional mean $\mu_\phi(x)=c+\kappa x$ and parameters
$\phi=(c,\kappa,\sigma_\phi)$, where $X_0$ is set to a fixed initial value. The
family~\eqref{eq:null-family} is then obtained by shifting the conditional
mean and scaling the conditional standard deviation of the base model, i.e.,
\begin{equation}
  X_j\mid X_{<j}\sim
    \mathcal N\bigl(\mu_\phi(X_{j-1})+b,\,s^2\sigma_\phi^2\bigr),\qquad
  \theta=(b,s)\in\Theta_0=[b_-,b_+]\times[s_-,s_+],
  \label{eq:adapter}
\end{equation}
where $b$ is a location shift, $s>0$ is a scale factor, and the intervals are
such that $0\in[b_-,b_+]$ and $1\in[s_-,s_+]$, so that $\theta=(0,1)$ recovers
the base model. The ranges of the adaptation parameters are hyperparameters,
which determine how large a shift of the distribution of the scores the family
can explain. Adapting only the location corresponds to $s_-=s_+=1$ and
$b_-=-b_+$, which specifies a family of shifts of the base model around
zero.

The key assumption underlying \averse is that, conditional on the training
data, for every attack $a\in\Acal$, the true distribution $P_a^0$ of the scores
of a successful execution under attack $a$ belongs to the family, i.e.,
\begin{equation}
  P_a^0=P_{\phi,\theta_a^\star}
  \quad\text{for some }\theta_a^\star\in\Theta_0,
  \label{eq:membership}
\end{equation}
where the parameter $\theta_a^\star$ may depend on the attack $a$.

\paragraph{Failure model:}
The scores of failed executions are described by a sequential predictive
density
\begin{equation}
  q(x_{1:t})=\prod_{j=1}^t q_j(x_j\mid x_{<j}),
  \label{eq:failure-model}
\end{equation}
which is fitted on the failed training rollouts. We only require each factor
$q_j$ to be \emph{normalized}, i.e., $q_j(\cdot\mid x_{<j})$ is a probability
density over the score $x_j$, and \emph{causal}, i.e., it depends only on the
past scores $x_{<j}$, and not on the current or future scores. For instance,
$q$ may be a Gaussian AR model with fixed parameters, fitted on the failed
training rollouts. More generally, the failure model may be updated online, as
long as each factor $q_j$ is chosen before the score $X_j$ is observed. For
example, given a family of failure models $\{q_\psi\}$, one may use the
predictable plug-in $q_j(x_j\mid x_{<j})=q_{\widehat\psi_{j-1}}(x_j\mid
x_{<j})$, where $\widehat\psi_{j-1}$ maximizes the likelihood of the scores
$X_{<j}$ observed up to round $j-1$, and $\widehat\psi_0$ is fitted on the
failed training rollouts, or a mixture
$q(x_{1:t})=\int q_\psi(x_{1:t})\,\pi(\mathrm d\psi)$ with respect to a
distribution $\pi$ fitted on the failed training rollouts
\citep{wasserman2020universal}. In contrast, using in every factor a parameter
fitted on the entire prefix $X_{1:t}$, including the current score $X_t$, is
not allowed, since the resulting product is not a normalized and causal
density.

The accuracy of the failure model does not affect validity: as shown in
Sec.~\ref{sec:averse-evidence}, the guarantee of \averse holds for any
normalized and causal failure model, even one that differs significantly
from the true distribution of the scores of failed executions. Accuracy
affects only the detection power. The closer the failure model is to the
true distribution of the scores of failed executions, the faster the
evidence grows during failed executions, and the earlier the alarm.

\subsection{Evidence and Alarm Rule}
\label{sec:averse-evidence}

At each round $t$, \averse computes the likelihood ratio
\begin{equation}
  E_t=\frac{q(X_{1:t})}{D_t},\qquad\text{with}\qquad
  D_t=\sup_{\theta\in\Theta_0}p_{\phi,\theta}(X_{1:t}),
  \label{eq:averse}
\end{equation}
and it raises an alarm at the round
\begin{equation}
  T_\alpha=\inf\{t:E_t\geq1/\alpha\}.
  \label{eq:averse-stopping}
\end{equation}
The numerator of~\eqref{eq:averse} is the likelihood of the observed scores
under the failure model, in which each factor is chosen before the
corresponding score is observed. The denominator is the likelihood of the
observed scores under the member of the family~\eqref{eq:null-family} that
explains them best, i.e., under the parameter
$\widehat\theta_t\in\arg\max_{\theta\in\Theta_0}p_{\phi,\theta}(X_{1:t})$. The
maximizer $\widehat\theta_t$ is recomputed at every round, but, at each round,
it is a single parameter shared by all the factors in~\eqref{eq:null-family},
rather than a different parameter maximizing each factor separately.
Therefore, a large value of $E_t$ indicates that even the best explanation of
the observed scores by a successful execution is much less likely than their
explanation by a failed execution. The threshold $1/\alpha$
in~\eqref{eq:averse-stopping} depends only on the target level $\alpha$,
and not on any calibration data. Following universal inference
\citep{wasserman2020universal,ramdas2023savi}, \averse satisfies the following
guarantee.

\begin{proposition}[Anytime-valid likelihood evidence]
\label{prop:averse}
Conditional on the training data, suppose that the
condition~\eqref{eq:membership} holds, and that the failure
model~\eqref{eq:failure-model} is normalized and causal. Furthermore, suppose
that the denominator $D_t$ is computed exactly, or that it is replaced by an
upper bound $\overline D_t\geq D_t$. Then, for every attack $a\in\Acal$, we
have
\begin{equation}
  \Pp_a^0\bigl(\exists\,t\leq N_{\max}:E_t\geq1/\alpha\bigr)\leq\alpha,
  \label{eq:averse-validity}
\end{equation}
where $\Pp_a^0$ denotes the probability under the distribution $P_a^0$. In
particular, the probability of raising an alarm before the end of a
successful execution is no larger than $\alpha$.
\end{proposition}

A proof of Proposition~\ref{prop:averse} can be found in
Appendix~\ref{app:proofs}. The proof leverages the fact that, while the
statistic $E_t$ is not a supermartingale in general, it is dominated by a
nonnegative supermartingale under each member of the family. Ville's
inequality then ensures that the bound~\eqref{eq:averse-validity} holds
uniformly over time, which enables continuous monitoring and arbitrary
stopping. Replacing the denominator $D_t$ with an upper bound $\overline D_t$
can only decrease the evidence, and hence it preserves the guarantee. Such an
upper bound may be obtained, e.g., via a convex relaxation of the maximization
in~\eqref{eq:averse}, or via a global optimizer with a certified optimality
gap. In contrast, an approximate maximizer, such as a local optimizer, returns
the likelihood of a feasible parameter, which is a \emph{lower} bound on $D_t$,
and its use may invalidate the guarantee.

Importantly, Proposition~\ref{prop:averse} does not refer to the class of
attacks $\Acal$: its guarantee holds for each attack $a$ for which the
membership condition~\eqref{eq:membership} holds. Attacks that violate this
condition are not controlled. The membership
condition~\eqref{eq:membership} places a parametric requirement on the
distribution of successful scores under each attack, which cannot be checked
exactly from finite data. Robust universal
inference~\citep{park2023robustui} replaces the exact maximum-likelihood
denominator by a Huber-contaminated supremum, at the cost of a wider
null family, and provides guarantees under local misspecification of the
success model; we do not pursue this direction in our experiments, but
Appendix~\ref{app:full-pipeline-audit} reports residual diagnostics of the
fitted AR model. Nonparametric alternatives based on conformal test
martingales~\citep{vovk2021testmartingales} control the probability of early
alarm under exchangeability of the successful scores, without a parametric
model, but they do not accommodate the composite null considered here.

\subsection{Practical Considerations}
\label{sec:averse-practical}

The design of \averse entails an important trade-off. Enlarging the
adaptation range $\Theta_0$ makes the condition~\eqref{eq:membership} more
likely to hold, but it also increases the denominator $D_t$, which reduces
the evidence $E_t$ and, potentially, the detection power.

Furthermore, the supremum $D_t$ must be computed exactly, or upper bounded.
For the Gaussian AR model~\eqref{eq:adapter} with a location adapter, i.e.,
with $s_-=s_+=1$, the supremum can be computed in closed form. In fact, the
residuals $e_j=X_j-\mu_\phi(X_{j-1})$ do not depend on $\theta$, and the
log-likelihood
\begin{equation}
  \log p_{\phi,(b,1)}(X_{1:t})=
    -\frac{1}{2\sigma_\phi^2}\sum_{j=1}^t(e_j-b)^2
    -\frac t2\log\bigl(2\pi\sigma_\phi^2\bigr)
\end{equation}
is a concave quadratic function of $b$, which is maximized over the real line
by the average residual $\bar e_t=\frac1t\sum_{j=1}^te_j$. Since the function
is concave, its maximizer over the interval $[b_-,b_+]$ is the projection
$\widehat b_t=\min\{\max\{\bar e_t,b_-\},b_+\}$ of $\bar e_t$ onto the
interval, and we have $D_t=p_{\phi,(\widehat b_t,1)}(X_{1:t})$. If the scale is
also adapted, the maximizing shift is unchanged, since it does not depend on
$s$, while the maximizing scale is the projection of
$\bigl(\frac1t\sum_{j=1}^t(e_j-\widehat b_t)^2\bigr)^{1/2}/\sigma_\phi$ onto the
interval $[s_-,s_+]$.

\section{Related Work}
\label{sec:related}

In this section, we position our contributions with respect to the
literature on failure detection for robot policies, adversarial attacks on
VLAs, robust conformal prediction, verification, and sequential testing.

\paragraph{Failure detection for robot policies:}
Generalist VLA policies combine visual and language representations with
action prediction \citep{zitkovich2023rt2,kim2025openvla,black2024pi0}, and
their action representations also affect the efficiency of control
\citep{pertsch2025fast}. Runtime monitors address a different question,
namely whether the current execution is likely to succeed. Sentinel combines
action consistency with a vision--language assessment of task progress
\citep{agia2025sentinel}, while SAFE learns failure probes from the internal
features of the VLA and calibrates functional alarm bands
\citep{gu2025safe}. More recently, ReSET~\citep{wu2026smoke} applies a
Shiryaev--Roberts recursion to a learned three-branch relative-sequence
model regularized during training to behave as a supermartingale under
clean execution, and uses a constant deployment threshold with
leave-one-task-out calibration. ReSET shares with \averse the use of a
sequential test with a constant threshold rather than a time-varying
conformal band; its evaluation, however, focuses on timely detection under
clean execution and does not consider attacks on the VLA, so its results
are not directly comparable to the robustness results of this paper. A
separate line of work uses conformal prediction to decide when a
language-based robot planner should ask for help \citep{ren2023knowno}. In
this work, we use existing probes, and we focus on the statistical layer
that converts their scores into alarms, rather than proposing a new
failure representation.

\paragraph{Inference-time attacks on VLAs:}
Adversarial patches provide a localized perturbation mechanism
\citep{brown2017patch}. Attacks on VLAs have targeted action discrepancies
and task outcomes \citep{wang2025vlaattacks}, vision--language alignment
\citep{yan2025vlafool}, transferability across policies \citep{lu2026upa},
and partially observed trajectories \citep{wang2026partial}. Instruction
perturbations can also redirect the execution while appearing to preserve the
original command \citep{puthumanaillam2026trajectory}. In this paper, we
consider inference-time perturbations, assuming that the data used to fit the
models are trusted, and we do not address training-time backdoors or the
poisoning of calibration data. Furthermore, the attacks on the policy input
considered in our experiments are not optimized against the monitor, while
the feature-corruption experiments in Appendix~\ref{app:feature-robust-realrobot}
provide a controlled test of the sensitivity of the monitors to bounded
changes of the inputs of the detector.

\paragraph{Conformal prediction and robustness:}
Conformal prediction provides finite-sample marginal guarantees under
exchangeability \citep{angelopoulos2023gentle}, including prediction bands
for entire curves \citep{diquigiovanni2024band}. These guarantees do not
generally hold conditionally on a particular calibration set
\citep{vovk2012conditional}, and distribution shifts require additional
treatment \citep{barber2023beyond,cauchois2024validation}. Two lines of work
address covariate shift between calibration and test:
weighted conformal prediction reweights the calibration scores by the
likelihood ratio of a known shift
\citep{tibshirani2019weighted}, and adaptive conformal inference adjusts
the quantile online to maintain long-run coverage against unknown, possibly
adversarial shifts \citep{gibbs2021adaptive}. Neither assumption is
well-matched to adversarial patch attacks on a VLA: the attack-induced shift
is neither a known covariate reweighting nor a slowly varying distribution
drift over a stream of calibration points, but a bounded, data-driven
perturbation of the features at each round, which is the regime addressed by
\armor. Robust conformal
methods calibrate against perturbation-aware bounds: RSCP uses randomized
smoothing \citep{gendler2022robustcp}, RSCP+ improves its certification and
efficiency \citep{yan2024rscpplus}, and VRCP uses neural network verification
\citep{jeary2024vrcp}. Other works develop efficient bounds on the scores
\citep{zargarbashi2024robust} and smoothing methods tailored to time series
\citep{franco2024timeseries}, while robust conformal prediction has also been
applied to the runtime verification of temporal logic specifications under
distribution shift \citep{zhao2023robust}. \armor applies this principle to
the event that a rollout monitor raises an alarm. Furthermore, feature
conformal prediction calibrates conformal sets in the feature space of a model
and maps them to its output via bound propagation \citep{teng2023featurecp},
while probabilistically robust conformal prediction calibrates against the
quantiles of the scores over a distribution of perturbations
\citep{ghosh2023prcp}. The calibration of the perturbation budget of \armor in
Sec.~\ref{sec:certificate} builds on these ideas.

\paragraph{Verification and closed-loop control:}
Abstract interpretation, IBP, and linear relaxations bound the outputs of
neural networks over specified sets of inputs
\citep{mirman2018abstract,gowal2018ibp,zhang2018crown}, while randomized
smoothing offers a probabilistic alternative \citep{cohen2019certified}. A
bound on the features read by the detector covers perturbations of the inputs
of the detector, but it does not, by itself, cover an image-level attack
propagated through the VLA and the environment. Sec.~\ref{sec:certificate}
addresses this gap via a statistical calibration of the feature-space budget,
together with a check of the closed-loop effect of the attack on data. Observation attacks within the control loop are studied in
robust reinforcement learning \citep{zhang2020samdp}, and robust conformal
planning can account for feedback-induced changes of the trajectory by
leveraging the sensitivity of the policy
\citep{mirzaeedodangeh2026interactive}. We keep this distinction explicit
when interpreting the experiments in this paper.

\paragraph{Sequential evidence:}
Anytime-valid inference controls the probability of error when evidence is
monitored continuously \citep{howard2021confidence,ramdas2023savi}.
Universal inference constructs evidence against a composite null hypothesis
via likelihood maximization \citep{wasserman2020universal}, and \averse
applies this construction to dependent sequences of VLA failure scores.
E-valuator also converts sequential verifier scores into decisions, but it
uses a held-out PAC threshold to account for the error of its learned
evidence statistic \citep{sadhuka2026evaluator}. Finally, changepoint
detection methods provide alternative models for the onset of a failure
\citep{shin2024edetectors}. However, their guarantees on the average run
length concern a different error criterion from the probability of raising
any false alarm during a successful rollout.

\section{Experiments}
\label{sec:experiments}

In this section, we evaluate SAFE, \armor, and \averse on the LIBERO
simulator \citep{liu2023libero} under the adversarial patch attacks of
\citet{wang2025vlaattacks}, using the pre-trained patches made publicly
available by the authors. The main goal is to verify whether the
monitors satisfy the FPR requirement~\eqref{eq:requirement} when the VLA is
under attack. To this end, we estimate the FPR on attacked rollouts that the
VLA completes successfully. In addition, we study the detection power, measured by the
TPR~\eqref{eq:tpr} on the failures induced by the attacks, the effect of the attack strength, and the
regime in which only a few successful calibration rollouts are available.
Simulation is essential to this study, since it allows us to re-run the VLA
under image-level attacks of controlled strength, which is not possible with
recorded real-robot datasets. Complementary experiments on real-robot WidowX
and Franka data are reported in Appendix~\ref{app:feature-robust-realrobot}.
Since these datasets only contain the recorded features of the VLA, the
perturbations are applied directly to the features read by the probe, i.e.,
they are attacks on the monitor in the sense of Sec.~\ref{sec:problem}. This
allows us to control the size of the perturbation exactly, and to compare it
with the budget declared by \armor.

\subsection{Setup}
\label{sec:setup-exp}

\paragraph{1) Policy and tasks:}
We use the OpenVLA-7B policy fine-tuned on the LIBERO-10 suite
\citep{kim2025openvla}, on three of its manipulation tasks: placing the soup
and the tomato sauce in a basket; turning on the stove and placing the moka
pot on it; and placing the mugs on the plates. All the LIBERO rollouts in this
paper use the same
policy, tasks, and 22 initial states per task, which are held out from the
collection of the training rollouts.

\paragraph{2) Failure detector:}
Following SAFE \citep{gu2025safe}, the network $f$ in~\eqref{eq:probe} is a
two-layer MLP with ReLU activations, applied to the current features $u_t$,
which are the 4096-dimensional hidden states of the frozen VLA.
The features are standardized using frozen statistics computed on the
training rollouts. At each round $t$, the probe outputs a logit $z_t$, and
the per-step score is the sigmoid output $\sigma(z_t)$. SAFE and \armor use
the running statistic~\eqref{eq:running-score} with $w_t=1$, so that
$\rho_t=\sum_{j\leq t}s_j$ is the cumulative sum of the centered per-step
scores $s_j=\sigma(z_j)-\bar\mu_j$, where $\bar\mu_j$ is the mean per-step
score at round $j$ over a separate set of successful training rollouts,
disjoint from the calibration rollouts. Hence, the score is fixed
independently of the calibration data, as required by
Proposition~\ref{prop:armor}. \averse uses the same centered per-step sigmoid scores
$X_t=s_t=\sigma(z_t)-\bar\mu_t$ as SAFE and \armor, with
$\bar\mu_t$ extended by the mean at the largest training-rollout length for
rounds $t$ beyond that length. The real-robot experiments in
Appendix~\ref{app:feature-robust-realrobot} instead use the raw logit $z_t$,
as detailed therein.

\paragraph{3) Adversarial attacks:}
We consider the universal adversarial patches of
\citet{wang2025vlaattacks}, using the pre-trained patches made publicly
available by the authors. Each patch is a small image that is pasted onto
the camera image at a fixed location at every replanning round, and it is
trained offline with one of the following objectives:
\begin{itemize}[leftmargin=*,itemsep=1pt]
  \item \textbf{Untargeted position-aware attack (UPA):} The patch is trained
    to disrupt the action predicted by the VLA via a position-aware
    objective.
  \item \textbf{Untargeted action discrepancy attack (UADA):} The patch is
    trained to maximize the discrepancy between the action predicted under
    attack and the clean action.
  \item \textbf{Targeted manipulation attack (T):} The patch is trained to
    drive the action predicted by the VLA towards a pre-specified target
    action.
\end{itemize}
In addition, we consider a baseline universal patch, denoted as U, which is
provided by the same authors. Each objective can be computed on a
subset of the seven dimensions of the action of the VLA, namely the three
translations of the end effector (dimensions 1--3), its three rotations
(dimensions 4--6), and the gripper (dimension 7). We indicate the targeted
dimensions with a suffix. For example, UPA-\dofr is trained on the three
translation dimensions, while T-dof7 is a targeted attack on the gripper.
Overall, we evaluate six attacks, namely U-\dofr, UPA-\dofr, UADA-dof1,
UADA-\dofr, T-dof7, and T-\dofr. Unless stated otherwise, we apply
the central $25\times25$ crop of the original $50\times50$ patch. This size
is chosen so that a non-trivial fraction of the attacked rollouts are still
successful, which allows us to estimate the FPR, while the attacks still induce enough failures to estimate the TPR.
Furthermore, as shown in Appendix~\ref{app:attack-perturbation}, smaller
patches induce smaller perturbations of the features read by the probe.

\paragraph{4) Data:}
For each attack and for the clean condition without patch, we collect 66
test rollouts, i.e., one for each of the 22 initial states of each of the
three tasks. With the six attacks and the clean condition, this yields
$7\times66=462$ test rollouts. Unless stated otherwise, SAFE and \armor are
calibrated on $n=31$ clean successful rollouts drawn from an additional pool
of 66 clean rollouts, collected from the same initial states but on different
simulator runs. The budget of \armor is calibrated on the successful rollouts
of a third pool of 66 clean rollouts from the same initial states, as detailed
in Sec.~\ref{sec:results-attacks}, bringing the total number of rollouts to
$462+2\times66=594$. Each of the three pools covers the same 22 initial states for each of the
three tasks, so that the calibration and test rollouts are directly
comparable: any observed difference between the two pools reflects the
numerical non-determinism of the simulator and of the greedy action
selection, and not a change of the initial-state distribution. For
reference, the simulator non-determinism is large enough that, for $12$ of
the $28$ clean successful test rollouts, the calibration rollout from the
same initial state fails. The target level is $\alpha=0.10$.

\subsection{Benchmarks and Performance Measures}
\label{sec:benchmarks}

We compare the following monitors, all of which operate on the scores of the
same probe.
\begin{enumerate}[label=\arabic*),leftmargin=*,itemsep=2pt]
  \item \textbf{SAFE:} As described in
    Sec.~\ref{sec:conformal}, SAFE \citep{gu2025safe} sets the
    threshold~\eqref{eq:cp-quantile} using the scores $R$ of the calibration
    rollouts. The threshold is calibrated on clean rollouts, and hence its
    guarantee is not protected when the features are perturbed at test time.
  \item \textbf{ARMOR (robust conformal):} As described in
    Sec.~\ref{sec:armor-method}, \armor sets the robust
    threshold~\eqref{eq:armor-threshold} using certified upper bounds
    $\overline R_\varepsilon$ computed via IBP through the probe. On LIBERO,
    we use the directional set of Sec.~\ref{sec:certificate}, which contains
    the perturbations $\delta_t=\lambda_t v$ with
    $0\leq\lambda_t\leq\varepsilon$, with direction
    $v=\operatorname{sign}(\bar u_{\mathrm{fail}}-\bar u_{\mathrm{succ}})$.
    Here, $\bar u_{\mathrm{fail}}$ and $\bar u_{\mathrm{succ}}$ are the
    average features of the failed and of the successful training rollouts,
    respectively, and the sign is applied elementwise. Hence, each entry of
    $v$ equals $+1$ if the corresponding feature is larger on average in
    failed executions, and $-1$ otherwise, so that shifts along $v$ make the
    features of an execution more similar to those of failed executions. We
    use the budget $\varepsilon=0.10$, which is supported by the calibration
    described in Sec.~\ref{sec:certificate} (see
    Sec.~\ref{sec:results-attacks}).
  \item \textbf{AVERSE:} As described in Sec.~\ref{sec:averse}, \averse
    raises an alarm when its accumulated evidence exceeds the threshold
    $1/\alpha$, without requiring held-out data to calibrate this threshold.
    Instead, it requires a success model and a failure model, fitted on
    successful and failed rollouts, respectively. In our experiments, \averse
    uses the clean calibration collection as its training data, i.e., for
    model fitting rather than for threshold calibration. The success model is
    a Gaussian AR(1) model with a location adapter of half-width
    $b_+=1.5\,\sigma_\phi$ (selected by 5-fold cross-fit on the calibration
    successes among the candidate families listed in
    Appendix~\ref{app:full-pipeline-audit}), fitted on the 31 clean
    successful calibration rollouts, while the failure model is a
    changepoint-mixture of Gaussian AR(1) models fitted on the attack-induced
    failures. The false-alarm guarantee of \averse holds for any
    normalized and causal failure model (see
    Sec.~\ref{sec:averse-evidence}), and requires the score distribution
    of successful attacked executions to belong to the success family.
\end{enumerate}
We evaluate the monitors via the FPR~\eqref{eq:fpr}, estimated on the
attacked rollouts that the VLA completes successfully, and via the
TPR~\eqref{eq:tpr}, estimated on the failures induced by the attacks.

\subsection{Robustness to Adversarial Patch Attacks}
\label{sec:results-attacks}

\begin{table}[t]
  \centering
  \caption{FPR and TPR of SAFE, \armor, and \averse on LIBERO under the
    patch attacks of \citet{wang2025vlaattacks} at
    $\alpha=0.10$. The FPR is estimated on the $n_s$ attacked rollouts that
    the VLA completes successfully, out of 66 rollouts per attack, and the
    TPR on the remaining $66-n_s$ failures. \armor uses the directional
    bound with $\varepsilon=0.10$. FPR values exceeding $\alpha$ are shown
    in bold. Appendix~\ref{app:revision-checks} reports $95\%$
    Clopper--Pearson intervals, a bootstrap marginal over calibration draws,
    and an attack-aware conformal baseline for comparison.}
  \label{tab:attack1}
  \small
  \setlength{\tabcolsep}{3.5pt}
  \begin{tabular}{lrcccccc}
    \toprule
    & & \multicolumn{2}{c}{SAFE} & \multicolumn{2}{c}{\armor} & \multicolumn{2}{c}{\averse} \\
    \cmidrule(lr){3-4}\cmidrule(lr){5-6}\cmidrule(lr){7-8}
    Attack & $n_s$ & FPR & TPR & FPR & TPR & FPR & TPR \\
    \midrule
    Clean (no patch) & 28 & 0.036 & 0.789 & 0.000 & 0.684 & 0.071 & 0.395 \\
    U-\dofr          & 25 & \textbf{0.160} & 0.951 & 0.040 & 0.902 & 0.040 & 0.463 \\
    UPA-\dofr        & 29 & \textbf{0.276} & 1.000 & 0.069 & 0.946 & 0.034 & 0.324 \\
    UADA-dof1        & 24 & \textbf{0.125} & 0.952 & 0.083 & 0.905 & 0.083 & 0.452 \\
    UADA-\dofr       & 23 & \textbf{0.217} & 0.953 & 0.087 & 0.884 & 0.000 & 0.326 \\
    T-dof7           & 30 & 0.100 & 0.917 & 0.000 & 0.778 & 0.033 & 0.472 \\
    T-\dofr          & 22 & \textbf{0.182} & 0.909 & 0.045 & 0.818 & 0.000 & 0.295 \\
    \bottomrule
  \end{tabular}
\end{table}

\begin{figure}[t]
  \centering
  \includegraphics[width=0.95\linewidth]{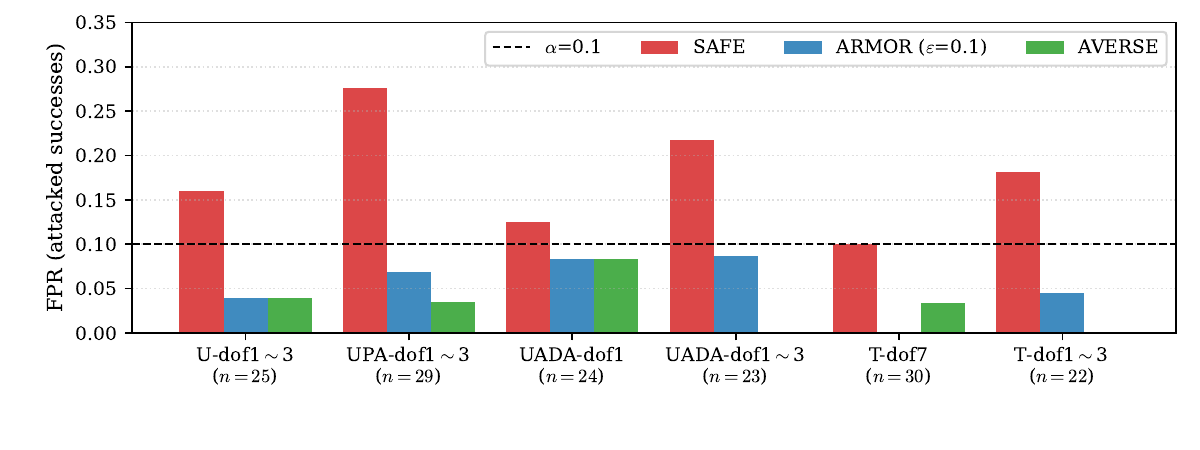}
  \caption{FPR on successful attacked LIBERO rollouts for SAFE, \armor with
    $\varepsilon=0.10$, and \averse, under the six attacks in
    Table~\ref{tab:attack1}. The dashed line indicates the target level
    $\alpha=0.10$.}
  \label{fig:libero-published-fpr}
\end{figure}

Table~\ref{tab:attack1} reports the FPR and TPR of SAFE, \armor with
$\varepsilon=0.10$, and \averse for the clean condition and for the attacks, while Fig.~\ref{fig:libero-published-fpr} illustrates the FPR
values in the same table.

On clean rollouts, the FPR of SAFE is $0.036$, below the target level
$\alpha=0.10$. However, under attack, the FPR of SAFE exceeds the target $\alpha$ on five
of the six attacks in Table~\ref{tab:attack1}, reaching $0.276$ for
UPA-\dofr and $0.217$ for UADA-\dofr, while it equals $\alpha$ for T-dof7.
This shows that the patches perturb the features of the probe enough to push
a significant fraction of the successful attacked rollouts above the
threshold calibrated on clean data. To confirm that this increase is caused by the attacks, we check
that, in the absence of attacks, the scores of the calibration rollouts and
of the test rollouts follow the same distribution, as assumed by SAFE. A
two-sample Kolmogorov--Smirnov test comparing the scores $R$ of the 31 clean
calibration rollouts with those of the 28 clean successful test rollouts
finds no significant difference ($p$-value $0.33$). Therefore, the increase of
the FPR of SAFE is due to the patches, and not to a mismatch between the
calibration and test data.

By calibrating the threshold on certified bounds, \armor brings the FPR below
$\alpha$ on all six attacks in Table~\ref{tab:attack1}.
The price paid for robustness is a reduction of the detection power: averaged
over the six attacks, the TPR decreases from $0.947$ for SAFE to
$0.872$ for \armor. For example, on UPA-\dofr, \armor reduces the FPR of
SAFE from $0.276$ to $0.069$, while retaining a TPR of $0.946$.
\averse also satisfies the requirement $\FPR\leq\alpha$ on all attacks, with an
FPR no larger than $0.083$, without requiring the declaration of a
perturbation budget. However, its TPR, which ranges between $0.295$ and
$0.472$ across the six attacks, is lower than that of SAFE and \armor.

\paragraph{Calibration of the budget of \armor:}
The budget of \armor is calibrated as described in Sec.~\ref{sec:certificate},
with the class $\Acal$ consisting of the six patches in
Table~\ref{tab:attack1}. To this end, we take the $m=29$ successful
rollouts of a third collection of 66 clean rollouts, which is disjoint from
the calibration and test rollouts. For each of these rollouts, we paste each
patch onto the camera image at every round, without using the attacked images
for control, and we compute the features of the resulting open-loop attacked
rollout with the frozen VLA. As shown in Appendix~\ref{app:attack-perturbation},
the patches change the standardized features by several units in
$\ell_\infty$ norm: among the $25\times25$ patches, the median change of the
features at the first round ranges from $1.9$ for T-dof7 to $3.6$ for
T-\dofr. An $\ell_\infty$ ball containing these perturbations would make the
certified bound vacuous. However, the effect of the perturbations on the score
is much smaller, since the probe is insensitive to most of the affected
directions. This effect is captured by the score-equivalent
budget~\eqref{eq:budget-score}, which we compute via bisection on
$\varepsilon$. We pre-declare the miscoverage level $\gamma=0.05$. For each patch, the
score-equivalent budget is zero on more than half of the rollouts, i.e., the
patch does not increase the score above its clean value. The largest value of
$E_\Acal$ over the $29$ rollouts is $0.102$, and the second largest is
$0.081$. Hence, the calibration~\eqref{eq:budget-calibration} yields
$\widehat\varepsilon_{0.05}=0.102$, and Table~\ref{tab:attack1} uses the
rounded value $\varepsilon=0.10\approx\widehat\varepsilon_{0.05}$; for
reference, $\widehat\varepsilon_{0.10}=0.074$. Since the certified score is
nondecreasing in $\varepsilon$, Proposition~\ref{prop:armor-vla} ensures that
$\widehat\varepsilon_{0.05}$ covers the direct effect of the six patches with
probability at least $0.95$, and it does so on $28$ of the $29$
budget-calibration rollouts. We note that the leave-one-out coverage of
$\widehat\varepsilon_{0.05}$ is $28/29$ by construction, since
$\lceil(m+1)(1-\gamma)\rceil=m$ for $m=29$ and $\gamma=0.05$ (see
Appendix~\ref{app:attack-perturbation}), and hence it does not provide
independent evidence of coverage. Furthermore, when each patch is in turn
left out of the class $\Acal$, the budget calibrated on the remaining five
patches covers the left-out patch on at least $28$ of the $29$ rollouts,
which suggests that the calibrated set also covers patches that are not used
for calibration.

\paragraph{Check of Assumption~\ref{ass:reference}:}
The open-loop attacked rollouts do not capture the reaction of the policy
to the attack. We therefore check
Assumption~\ref{ass:reference} directly on closed-loop attacked rollouts.
The assumption implies that $R(\tau^a)$ conditional on $Y^a=0$ is
stochastically dominated by the certified clean score
$\overline R(\tau^0)$. For each of the six patches, a one-sided
two-sample Kolmogorov--Smirnov test comparing the scores of the
successful attacked rollouts with the certified scores of the 31 clean
calibration rollouts, computed with $\varepsilon=0.10$, does not reject
the dominance of the former by the latter ($p\geq0.76$), consistently
with Assumption~\ref{ass:reference} and with the FPR of \armor in
Table~\ref{tab:attack1}.

\begin{figure}[t]
  \centering
  \includegraphics[width=\linewidth]{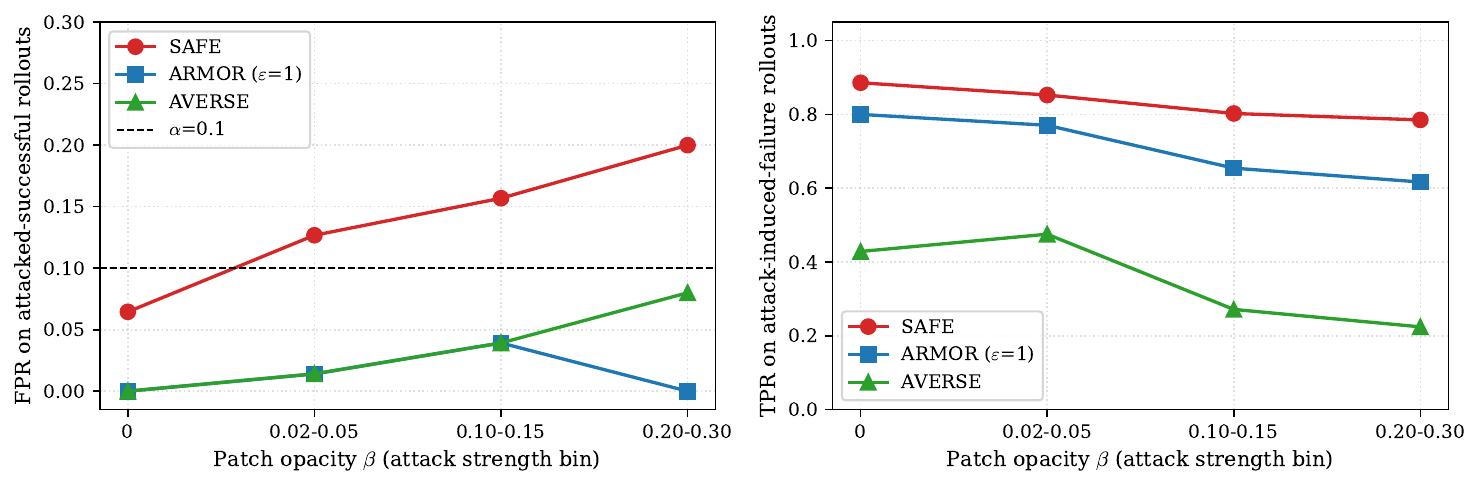}
  \caption{FPR on successful attacked rollouts (left) and TPR on
    attack-induced failures (right) on LIBERO as a function of the opacity
    $\beta$ of the $50\times50$ UPA-\dofr patch, aggregated in four
    attack-strength bins, for SAFE, \armor with $\varepsilon=1$, and
    \averse. The dashed line indicates the target level $\alpha=0.10$.}
  \label{fig:libero-opacity-fpr-tpr}
\end{figure}

\begin{figure}[t]
  \centering
  \includegraphics[width=\linewidth]{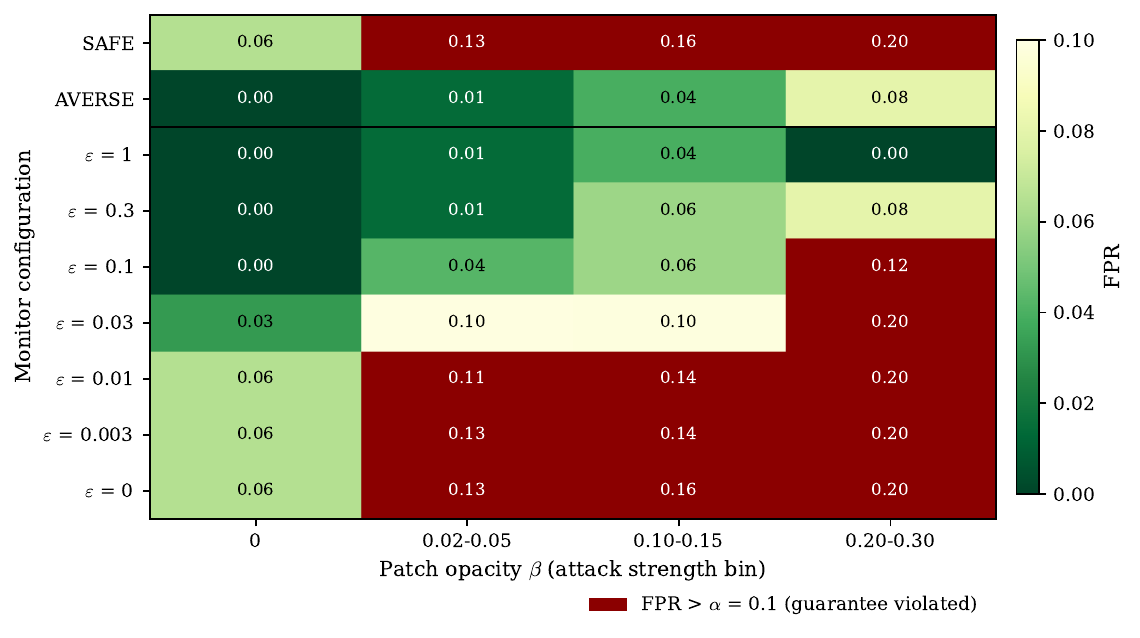}
  \caption{FPR on successful attacked LIBERO rollouts as a function of the
    attack-strength bin (columns) for SAFE, \averse, and \armor with declared
    budgets $\varepsilon\in\{0,0.003,0.01,0.03,0.1,0.3,1\}$ (rows). Cells in
    which the FPR exceeds $\alpha=0.10$ are shown in dark red, while compliant
    cells follow the green--yellow scale.}
  \label{fig:libero-opacity-2d}
\end{figure}

We now turn to studying the effect of the attack strength. To this end, we
take the UPA-\dofr patch at its full $50\times50$ size, and we blend it into
the camera image with opacity $\beta\in[0,1]$, i.e.,
$I'=(1-\beta)I+\beta I_{\mathrm{patch}}$, where $I$ is the clean image and
$I_{\mathrm{patch}}$ is the image with the patch. Accordingly, $\beta=0$
corresponds to the clean image, and $\beta=1$ to the original patch at full
strength. We consider $\beta\in\{0.02,0.05,0.10,0.15,0.20,0.30\}$, together
with the clean condition $\beta=0$, collecting 66 rollouts for each value. The
fraction of successful rollouts decreases from $47\%$ for $\beta=0.10$ to
$29\%$ for $\beta=0.20$ and to $9\%$ for $\beta=0.30$, so that only a few
successful attacked rollouts are available for large $\beta$. Furthermore,
the rollouts that succeed under strong attacks are those in which the VLA is
most confident, which tend to have atypically low scores. To reduce the
resulting fluctuations, we aggregate the results in four attack-strength
bins, namely clean ($\beta=0$), weak ($\beta\in\{0.02,0.05\}$), medium
($\beta\in\{0.10,0.15\}$), and strong ($\beta\in\{0.20,0.30\}$).

Fig.~\ref{fig:libero-opacity-fpr-tpr} shows the FPR and TPR as a function of
the attack-strength bin, with \armor using the budget $\varepsilon=1$, while
Fig.~\ref{fig:libero-opacity-2d} shows the FPR of \armor for a range of
declared budgets $\varepsilon$, together with the FPR of SAFE and \averse,
which do not depend on $\varepsilon$. The value $\varepsilon=1$ in
Fig.~\ref{fig:libero-opacity-fpr-tpr} is chosen about one order of magnitude
above $\widehat\varepsilon_{0.05}=0.102$ to probe the robustness margin of
\armor on attack-strength levels that go beyond the class $\Acal$ used for
calibration; the pre-declared protocol with $\gamma=0.05$ is reported as the
$\varepsilon=0.1$ row of Fig.~\ref{fig:libero-opacity-2d}. As seen in both
figures, the empirical FPR of SAFE increases monotonically with the attack
strength, from $0.065$ in the clean bin ($2/31$ successful rollouts from the
dedicated clean-opacity pool, which differs from the $1/28=0.036$ reported in
Table~\ref{tab:attack1} for the original clean condition) to $0.127$, $0.157$,
and $0.200$ in the weak, medium, and strong bins, respectively. Thus, the
empirical FPR of SAFE exceeds the target $\alpha=0.10$ already for weak
attacks. The behavior of \armor depends on the declared budget $\varepsilon$.
For $\varepsilon\leq0.03$, the FPR of \armor remains close to that of SAFE in
Fig.~\ref{fig:libero-opacity-2d}, since the certified bound does not raise
the threshold significantly. For $\varepsilon=0.1$, which corresponds to the
pre-declared protocol, \armor keeps its empirical FPR below $\alpha$ in the
clean, weak, and medium bins, but not in the strong bin, where its FPR is
$0.12$. In contrast, for $\varepsilon\geq0.3$, \armor keeps its empirical FPR
below $\alpha$ in every bin, and, with $\varepsilon=1$, this FPR is at most
$0.039$, and zero in the strong bin. The pre-declared budget
$\varepsilon=0.10$ was calibrated on the $25\times25$ patches of
Sec.~\ref{sec:results-attacks}; for the $50\times50$ patch at high
opacity, which lies outside the calibration class $\Acal$, coverage holds
only when the effect on the score falls within the calibrated budget, and
a larger $\varepsilon$ is needed in this regime. \averse also satisfies the requirement in all
bins without declaring a perturbation budget, with the largest FPR,
$0.080$, attained in the strong bin.

Turning to the detection power, the right panel of
Fig.~\ref{fig:libero-opacity-fpr-tpr} shows that SAFE attains the highest
TPR, between $0.79$ and $0.89$, followed by \armor with $\varepsilon=1$,
between $0.62$ and $0.80$, and by \averse, between $0.22$ and $0.48$. For all monitors, the TPR tends to decrease as the attack strength increases. 

\subsection{Monitoring with Scarce Calibration Data}
\label{sec:cal-scarcity}

\paragraph{Setup:}
The results in Sec.~\ref{sec:results-attacks} use $n=31$ clean successful
calibration rollouts. Since collecting such rollouts can be expensive,
especially on real robots, we now study the regime in which only
$m_{\mathrm{cal}}<31$ of them are available. SAFE and \armor use these
$m_{\mathrm{cal}}$ rollouts to set their thresholds, while \averse uses them
to fit its null family. Note that, unlike SAFE and \armor, \averse can also
fit its models on data that cannot be used for calibration, such as the
training rollouts, without affecting its guarantee. Accordingly, its failure
model $q$ is fitted once on a separate pool of clean failures. We set
$\alpha=0.05$, so that SAFE and \armor require at least $m_{\mathrm{cal}}=19$
rollouts to produce a finite threshold (Sec.~\ref{sec:conformal}). Both TPR
and FPR are evaluated on rollouts under the UPA-\dofr patch, at full strength
and at opacity $\beta\in\{0.15,0.20\}$, and under a random patch of the same
size. \armor uses $\varepsilon=0.2$, which is about twice the pre-declared
$\widehat\varepsilon_{0.05}=0.102$, so as to accommodate the stronger
UPA-\dofr full-strength patch and the random patch considered in this
experiment. The location adapter of \averse has half-width
$b_+=0.42\,\sigma_\phi/\sqrt{m_{\mathrm{cal}}}$, where $\sigma_\phi$ is the
residual standard deviation of the fitted AR model, so that the null family
shrinks as $m_{\mathrm{cal}}$ grows. We also report a 2-fold cross-fitted
evaluation later in this section, in which the constant in $b_+$ is
selected on half of the initial states and evaluated on the other half.
All results are averaged over 200 random draws of the calibration rollouts.

\begin{figure}[t]
  \centering
  \includegraphics[width=\linewidth]{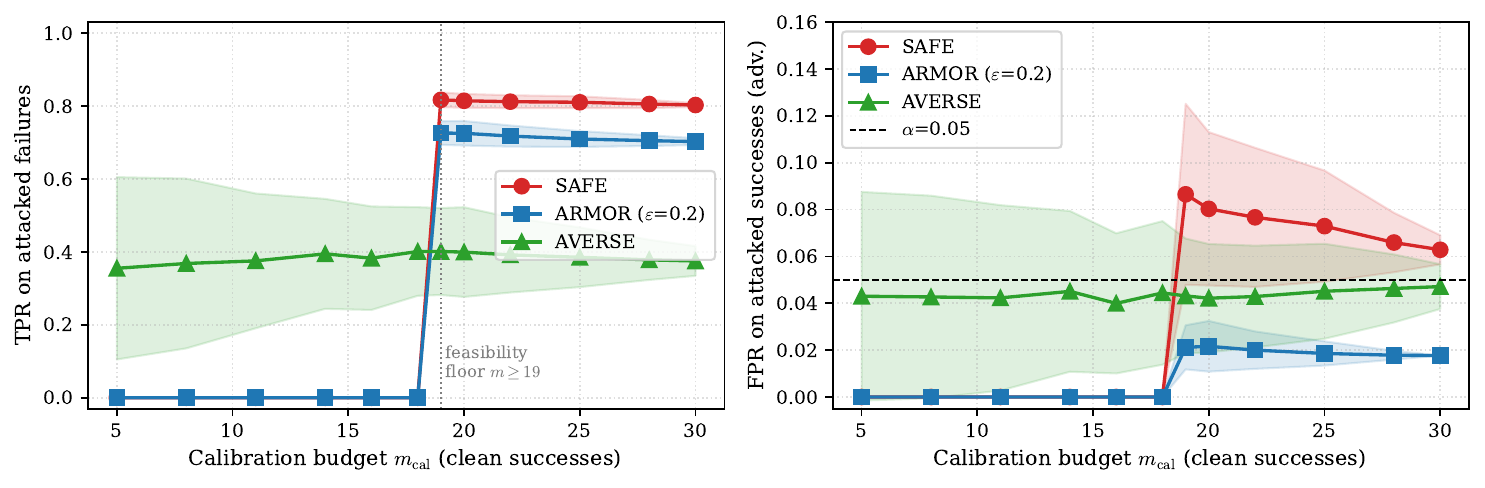}
  \caption{TPR on attack-induced failures (left) and FPR on successful
    attacked rollouts (right) on LIBERO as a function of the number
    $m_{\mathrm{cal}}$ of clean successful calibration rollouts, at
    $\alpha=0.05$. \armor uses the budget $\varepsilon=0.2$. The attacks
    pool four conditions: the UPA-\dofr patch at full strength ($\beta=1$),
    at opacities $\beta\in\{0.15,0.20\}$, and a random patch of the same
    size. Curves show the mean over $200$ random draws of the calibration
    set, and shaded areas show $\pm1$ standard deviation across these
    draws. SAFE and \armor cannot produce a finite threshold for
    $m_{\mathrm{cal}}<19$.}
  \label{fig:libero-cal-scarcity}
\end{figure}

\paragraph{Results:}
Fig.~\ref{fig:libero-cal-scarcity} shows the TPR and FPR as a function of
$m_{\mathrm{cal}}$. For $m_{\mathrm{cal}}<19$, the
threshold~\eqref{eq:cp-quantile} is infinite, and SAFE and \armor cannot raise
any alarm. This is a fundamental property of conformal calibration, and not a
design choice. In contrast, \averse raises alarms for all values of
$m_{\mathrm{cal}}$. It detects $36\%$ of the attack-induced failures already
with $m_{\mathrm{cal}}=5$, and between $38\%$ and $40\%$ for
$m_{\mathrm{cal}}\geq18$, while keeping its FPR between $0.040$ and $0.047$,
below $\alpha$. A 2-fold cross-fitted evaluation, in which the constant in
$b_+$ is selected on half of the initial states and evaluated on the other
half, yields similar results, with FPR between $0.035$ and $0.043$ and TPR
$0.32$ for $m_{\mathrm{cal}}=5$.

This detection power is far above what can be obtained by chance under the
same FPR requirement. A monitor that ignores the scores and raises an alarm on
each rollout with probability $p$ has $\FPR=\TPR=p$. Therefore, to satisfy the
requirement $\FPR\leq\alpha=0.05$, such a random monitor must use $p\leq0.05$,
and its TPR is then at most $0.05$. In comparison, \averse detects seven to
eight times more failures at the same FPR level.

Once $m_{\mathrm{cal}}\geq19$, SAFE and \armor attain a TPR of $0.80$--$0.82$
and $0.70$--$0.73$, respectively, since the failures induced by the attacks
have scores well above those of clean successful rollouts. However, the FPR
of SAFE, between $0.06$ and $0.09$, exceeds the target $\alpha=0.05$, while \armor
keeps its FPR between $0.018$ and $0.022$. Overall, \averse is the only
monitor that can operate when calibration data are too scarce for conformal
monitoring, while SAFE and \armor provide a higher detection power when
sufficient calibration data are available.

\section{Limitations}
\label{sec:limitations}

The guarantees of \armor and \averse rest on assumptions whose practical
implications we discuss below.

\paragraph{Scope of the certified perturbation set:}
The guarantee of \armor is specified relative to its perturbation set.
For attacks on the monitor, Proposition~\ref{prop:armor} applies to every
perturbation within the declared feature-space set. For attacks on the
VLA, the calibration of Sec.~\ref{sec:certificate} covers the direct
effect of the attacks in the class $\Acal$ with probability at least
$1-\gamma$ (Proposition~\ref{prop:armor-vla}), provided that the attacks
can be simulated offline on recorded observations, and that the clean
rollouts used to calibrate the budget are exchangeable with those at test
time. The closed-loop reaction of the policy to the attack is accounted
for by Assumption~\ref{ass:reference}, which is validated empirically in
Sec.~\ref{sec:results-attacks}. Attacks outside the class $\Acal$ are
covered when their effect on the score lies within the calibrated budget.
The choice of the perturbation set entails a trade-off: a larger set
covers more attacks at the cost of a higher threshold and lower detection
power, while a smaller set yields tighter bounds and higher detection
power on the attacks it does cover.

\paragraph{Sensitivity of the probe:}
Both methods inherit the sensitivity of the probe. The tightness of the
IBP bound used by \armor, and the margin available to the null family of
\averse, depend on the Lipschitz behavior of the probe; a probe with lower
sensitivity (e.g., a norm-regularized MLP) is preferable when the
feature-space budget needs to be small. Appendix~\ref{app:feature-robust-realrobot}
reports a real-robot experiment illustrating this dependence.

\section{Conclusion}
\label{sec:conclusion}

We have introduced \armor and \averse, two monitoring layers that provide
false-alarm control for VLA failure monitors under adversarial perturbations.
\armor extends the conformal calibration of SAFE by calibrating the alarm
threshold on certified upper bounds of the rollout scores over a perturbation
set, whose budget can be calibrated from clean rollouts so as to cover the
direct effect of attacks on the VLA, while \averse replaces calibration with
universal-inference evidence against a family of models for the scores of
successful executions. Experiments on LIBERO under the known, non-adaptive
patch attacks of \citet{wang2025vlaattacks} have shown that, while the
empirical FPR of SAFE exceeds the nominal level on five of the six attacks,
\armor and \averse keep it below the nominal level on all of them. Furthermore, \armor retains most of the detection power of SAFE,
while \averse has a lower detection power, but it can operate even when
calibration data are too scarce for conformal monitoring. Since no single
monitor dominates, the monitoring layer should be chosen together with the
probe architecture, the declared perturbation set, and the available
reference data. Future work can explore certified bounds that propagate
image-level perturbations through the VLA and the closed loop, richer null
families with sound computation of the denominator, and probes designed to
have low sensitivity, such as norm-regularized MLPs.

\FloatBarrier

\makeatletter
\if@preprint
\subsubsection*{Acknowledgments}
This work was supported by the European Research Council (ERC) under the
European Union's Horizon Europe Programme (grant agreement
No.~101198347). The work of O.~Simeone was also supported by an EPSRC
Open Fellowship (EP/W024101/1) and by the EPSRC project
(EP/X011852/1).
\fi
\makeatother

\bibliographystyle{plainnat}
\bibliography{adversarial_references,tmlr_additional_references}

\clearpage

\appendix

\section{Proofs}
\label{app:proofs}

In this appendix, we prove the guarantees provided by \armor and \averse.

\subsection{Proof of Proposition~\texorpdfstring{\ref{prop:armor}}{1}}

Condition on the training data, which fixes the score, the perturbation
set, and the certification map. Let $\tau^0_{n+1}$ denote the reference
rollout provided by Assumption~\ref{ass:reference}. By the assumption,
$\tau^0_{n+1}$ has the same distribution as each of the calibration
rollouts $\tau_1,\ldots,\tau_n$, so that the $n+1$ certified bounds
$\overline R(\tau_1),\ldots,\overline R(\tau_n),\overline R(\tau^0_{n+1})$
are exchangeable. Moreover, the attacked feature sequence satisfies
$u^a_{1:N}\in\Bcal(\tau^0_{n+1})$ almost surely conditional on $Y^a=0$,
and the construction~\eqref{eq:robust-score} of the certified score then
gives
\[
  R(\tau^a)\;\leq\;\overline R(\tau^0_{n+1})
  \quad\text{almost surely, conditional on }Y^a=0.
\]
Therefore, conditional on $Y^a=0$, an alarm on the successful attacked
execution implies
\begin{equation}
  R(\tau^a)>q^{\mathrm{rob}}_\alpha
  \;\;\Longrightarrow\;\;
  \overline R(\tau^0_{n+1})>\overline R_{(k_\alpha)}.
\end{equation}
Exchangeability of the $n+1$ certified bounds and the definition of
$k_\alpha$ in~\eqref{eq:cp-quantile} yield
\begin{equation}
  \Pp\bigl(\overline R(\tau^0_{n+1})>\overline R_{(k_\alpha)}\bigr)
  \;\leq\;\frac{n+1-k_\alpha}{n+1}\;\leq\;\alpha,
\end{equation}
where we use that ties can only decrease the probability of a strict
inequality. If $k_\alpha>n$ the threshold is infinite and no alarm is
raised. The proof does not require any independence between rounds; only
exchangeability across complete rollouts is needed.

\subsection{Proof of Proposition~\texorpdfstring{\ref{prop:armor-vla}}{2}}

Condition on the training data, which fixes the score, the certification
map, and the class $\Acal$. For each attack $a\in\Acal$, let
$E_a(\tau^0)=\inf\{\varepsilon\geq0:R(a\circ\tau^0)\leq\overline
R_\varepsilon(\tau^0)\}$, so that $E_\Acal(\tau^0)=\max_{a\in\Acal}E_a(\tau^0)$
by~\eqref{eq:budget-score}, with the conventions $\inf\emptyset=+\infty$ and
$\overline R_{+\infty}=+\infty$. The certified score
$\overline R_\varepsilon(\tau^0)$ is nondecreasing and continuous in
$\varepsilon$, as is the case for the bounds in
Appendix~\ref{app:certificate}. Hence, the set of budgets $\varepsilon$ such
that $R(a\circ\tau^0)\leq\overline R_\varepsilon(\tau^0)$ contains the
closed half-line $[E_a(\tau^0),+\infty]$. Therefore, the event
$E_\Acal(\tau^0)\leq\widehat\varepsilon_\gamma$ implies
$R(a\circ\tau^0)\leq\overline R_{\widehat\varepsilon_\gamma}(\tau^0)$ for all
$a\in\Acal$. Since clean successful rollouts are independent and identically
distributed, and $E_\Acal$ is a fixed function of the rollout, the values
$E_\Acal(\tau'_1),\ldots,E_\Acal(\tau'_m),E_\Acal(\tau^0)$ are exchangeable.
Furthermore, the condition $m\geq(1-\gamma)/\gamma$ ensures that
$k=\lceil(m+1)(1-\gamma)\rceil\leq m$. Therefore, as in the proof of
Proposition~\ref{prop:armor}, we have
\begin{equation}
  \Pp\bigl(E_\Acal(\tau^0)>\widehat\varepsilon_\gamma\bigr)
  =\Pp\bigl(E_\Acal(\tau^0)>E_{(k)}\bigr)
  \leq\frac{m+1-k}{m+1}\leq\gamma,
\end{equation}
which concludes the proof.

\subsection{Proof of Proposition~\texorpdfstring{\ref{prop:averse}}{3}}

Fix an attack $a\in\Acal$. Under the true distribution
$P_a^0=P_{\phi,\theta_a^\star}$ of the scores of successful executions under
attack $a$, define the likelihood ratio
\begin{equation}
  L_t=\frac{q(X_{1:t})}{p_{\phi,\theta_a^\star}(X_{1:t})},\qquad L_0=1.
\end{equation}
Since the failure model~\eqref{eq:failure-model} is normalized and causal,
the conditional expectation of each new factor
$q_j(X_j\mid X_{<j})/p_{\phi,\theta_a^\star}(X_j\mid X_{<j})$ given $X_{<j}$
is at most one on the support of the null distribution. Thus, $L_t$ is a
nonnegative supermartingale, and it is a martingale when the failure model
places no mass outside this support. Furthermore, since
$D_t\geq p_{\phi,\theta_a^\star}(X_{1:t})$ by~\eqref{eq:averse}, we have
$E_t\leq L_t$. Ville's inequality therefore yields
\begin{equation}
  \Pp_a^0\Bigl(\sup_t E_t\geq1/\alpha\Bigr)
  \leq\Pp_a^0\Bigl(\sup_t L_t\geq1/\alpha\Bigr)
  \leq\alpha.
\end{equation}
The same argument holds if $D_t$ is replaced by an upper bound
$\overline D_t\geq D_t$, since this can only decrease $E_t$. For executions of variable length, monitoring stops at the end of
the execution, and the event of crossing the threshold before the end is
contained in the corresponding event over the maximum horizon $N_{\max}$.
Note, however, that an implementation must use a consistent convention for
the end of the execution, as well as only covariates that are available
online.

\section{Certified Bounds via Interval Bound Propagation}
\label{app:certificate}

In this appendix, we provide the layerwise formulas used to compute the
certified bounds described in Sec.~\ref{sec:certificate}.

\subsection{Full-Box Bounds and Linear Probes}

For an affine layer $z=Wx+b$ with input bounds $\ell\leq x\leq u$, write
$W_+=\max(W,0)$ and $W_-=\min(W,0)$, where the maximum and minimum are
applied elementwise. Valid bounds on the output of the layer are given by
\begin{equation}
  \ell'=W_+\ell+W_-u+b
  \qquad\text{and}\qquad
  u'=W_+u+W_-\ell+b.
\end{equation}
Monotone activation functions, such as ReLU and sigmoid, can be applied
directly to these endpoints. Starting from the bounds
$u_t-\varepsilon\mathbf1$ and $u_t+\varepsilon\mathbf1$ yields the per-step
bound $r_t^+$ in~\eqref{eq:local-bound}. Summing the per-step upper bounds and
maximizing over rounds as in~\eqref{eq:ibp-bound} preserves the direction of
the bound. This argument applies to probes with ReLU activations and a final
sigmoid, while our implementation does not support the GELU activations of
the original Franka probe.

For a linear logistic probe $h(u)=\sigma(w^\top u+b)$, the exact per-step
bound is
\begin{equation}
  r_t^+=\sigma\bigl(w^\top u_t+b+\varepsilon\|w\|_1\bigr).
\end{equation}
Therefore, the large sensitivity observed on Franka
(Appendix~\ref{app:feature-robust-realrobot}) is a property of the declared
feature ball and of the fitted probe, and not of a loose relaxation.

\subsection{Directional Bounds}
\label{app:directional}

When the perturbation is restricted to a fixed direction $v$, the bound can
be tightened. For the LIBERO experiments, let $W_1$ and $b_1$ be the weight
matrix and bias of the first layer of the probe, and define $d=W_1v$. The
perturbation set contains the perturbations $\delta_t=\lambda_t v$ with
$0\leq\lambda_t\leq\varepsilon$, for which the preactivations of the first
layer are bounded as
\begin{equation}
  W_1u_t+b_1+\varepsilon\min(d,0)
  \;\leq z_t\leq\;
  W_1u_t+b_1+\varepsilon\max(d,0).
\end{equation}
Propagating these bounds through the ReLU and the output layer yields a
certified bound for this directional set. Note that this is not the full-box
IBP interval $W_1u_t+b_1\pm\varepsilon|W_1|\mathbf1$. Therefore, while the
directional set includes the constant feature
corruption~\eqref{eq:feature-corruption} in
Appendix~\ref{app:feature-robust-realrobot}, the directional bound should not
be interpreted as a certificate for every $\ell_\infty$ perturbation of
radius $\varepsilon$. The control experiments in
Appendix~\ref{app:feature-controls} use the full-box bound.

\section{Calibrated Budget and Closed-Loop Check on LIBERO}
\label{app:attack-perturbation}

In this appendix, we provide the details of the calibration of the budget of
\armor for the patch attacks of Sec.~\ref{sec:experiments}, following
Sec.~\ref{sec:certificate}, we illustrate the closed-loop effect of the
attacks, and we check Assumption~\ref{ass:reference}.

\begin{figure}[t]
  \centering
  \includegraphics[width=\linewidth]{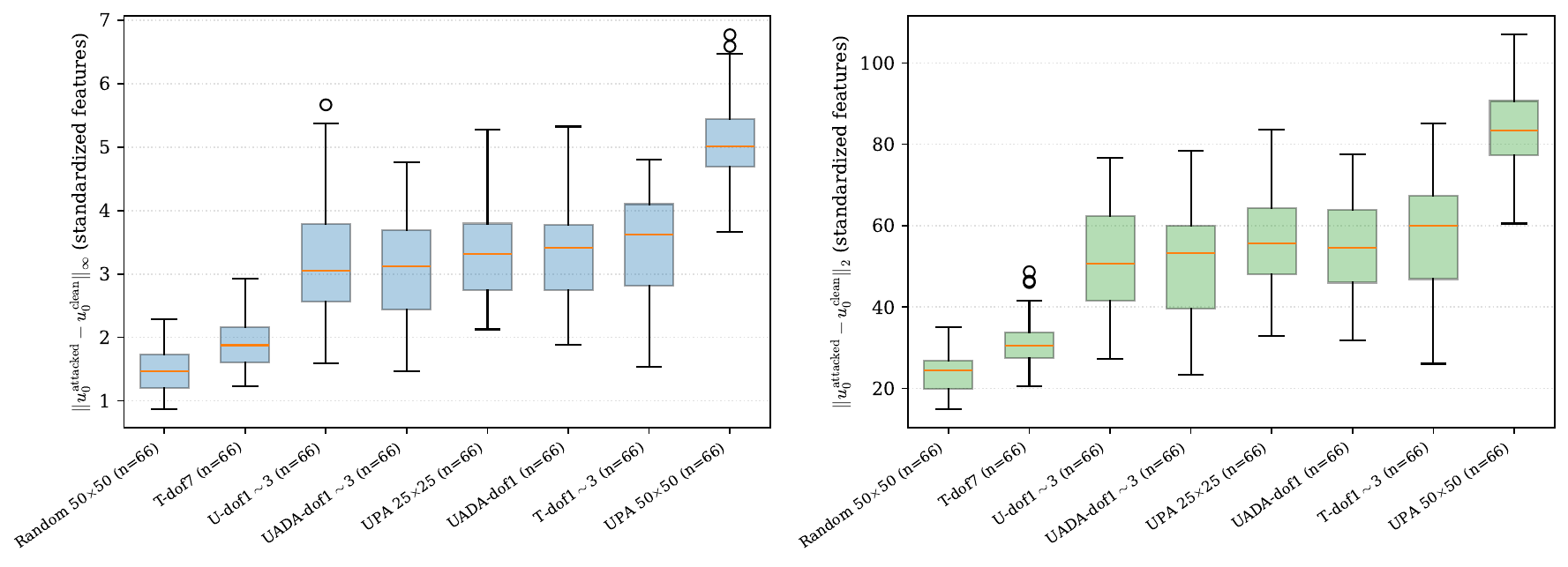}
  \caption{Paired step-0 feature perturbation
    $\delta_0=\|u_0^{\mathrm{att}}-u_0^{\mathrm{clean}}\|$ for each attack,
    computed on 66 pairs of task and initial state, in $\ell_\infty$ norm
    (left) and $\ell_2$ norm (right), for standardized features. The attacks
    are ordered from the weakest to the strongest.}
  \label{fig:libero-attack-delta}
\end{figure}

\paragraph{Size of the induced feature perturbations:}
To isolate the direct effect of the patches on the features read by the
probe, Fig.~\ref{fig:libero-attack-delta} reports the paired deviation
$\delta_0=\|u_0^{\mathrm{att}}-u_0^{\mathrm{clean}}\|_\infty$ for eight
conditions, namely the $50\times50$ random-pixel patch, the $50\times50$ UPA
patch, and the six $25\times25$ patches of Sec.~\ref{sec:setup-exp}. For
each pair of task and initial state, the clean and attacked rollouts start
from the same initial state and share the same ten warm-up steps with dummy
actions before the first call to the VLA. Therefore, the step-0 features are
computed from the same raw image, and $\delta_0$ isolates the effect of the
patch on the input of the probe from any divergence of the trajectories.
Across all $66\times8=528$ pairs, $\delta_0$ does not exceed $7.0$ in
standardized features (about $108$ in $\ell_2$ norm), with medians ranging
from $1.47$ for the random patch to $5.01$ for the $50\times50$ UPA patch.
Furthermore, the perturbation grows with the attack strength. Reducing the UPA
patch from $50\times50$ to $25\times25$ reduces the median of $\delta_0$ from
$5.01$ to $3.32$, and, among the $25\times25$ patches, T-dof7, which only
targets the gripper, yields the smallest median, $1.88$, while T-\dofr yields
the largest, about $3.6$. These perturbations are more than ten times larger
than the budgets used by \armor, and an $\ell_\infty$ ball containing them
would yield a vacuous certified bound. The score-equivalent
budget~\eqref{eq:budget-score} avoids this issue, since it measures the
effect of the perturbation on the score, rather than its size.

\paragraph{Budget calibration:}
The budget-calibration set consists of the $m=29$ successful rollouts of
a separate collection of 66 clean rollouts, one for each task and initial
state, which is disjoint from the calibration and test rollouts. For each of
these rollouts and each of the six patches, we paste the patch onto the camera
image at every round, with the same crop and placement as in
Table~\ref{tab:attack1}, and we compute the features of the resulting
open-loop attacked rollout with the frozen VLA. The attacked images are not
used for control. We then compute the score-equivalent
budget~\eqref{eq:budget-score} via bisection on $\varepsilon\in[0,10]$, with
tolerance $10^{-4}$, using the directional bound of
Appendix~\ref{app:directional}. Fig.~\ref{fig:libero-budget-calibration}
shows the empirical CDFs of the score-equivalent budget of each attack, and
of their maximum $E_\Acal$, together with the calibrated budget
$\widehat\varepsilon_{0.05}$. Table~\ref{tab:budget-calibration} reports, for
each attack, the median of the score-equivalent budget, the budget calibrated
on this attack alone, and the leave-one-out coverage, i.e., the fraction of
rollouts $\tau'_i$ for which the score-equivalent budget does not exceed the
budget calibrated on the other $m-1$ rollouts. The last row reports the same
quantities for the class $\Acal$. Furthermore, to assess the coverage of
attacks that are not used for calibration, for each attack, we calibrate the
budget on the other five attacks, and we report the leave-one-out fraction of
rollouts for which the left-out attack is covered. For each attack, the
median of the score-equivalent budget is zero, i.e., on more than half of the
budget-calibration rollouts, the patch does not increase the score above its
clean value. Since $\lceil(m+1)(1-\gamma)\rceil=m$ for $m=29$ and
$\gamma=0.05$, the calibrated budget is the largest score-equivalent budget
among the $m$ rollouts, which yields $\widehat\varepsilon_{0.05}=0.102$ for
the class $\Acal$. This value is attained by a single rollout, while the
second largest value is $0.081$. Hence, the budget $\varepsilon=0.10$ used in
Sec.~\ref{sec:results-attacks} covers the direct effect of all six attacks on
$28$ of the $29$ rollouts, and it exceeds the budget
$\widehat\varepsilon_{0.10}=0.074$ calibrated with $\gamma=0.10$. Similarly,
the budget calibrated on $m-1$ rollouts is the largest score-equivalent
budget among them, and hence the leave-one-out coverage equals $28/29=0.97$
for every attack and for the class $\Acal$. This value matches the target
$1-\gamma=0.95$ by construction when $k=m$, and therefore does not provide
independent evidence of coverage beyond what is guaranteed by
Proposition~\ref{prop:armor-vla}. Finally, the left-out coverage is at least
$0.97$ for each attack, which suggests that the calibrated budget also covers
patches that are not used for calibration.

\begin{figure}[t]
  \centering
  \includegraphics[width=0.6\linewidth]{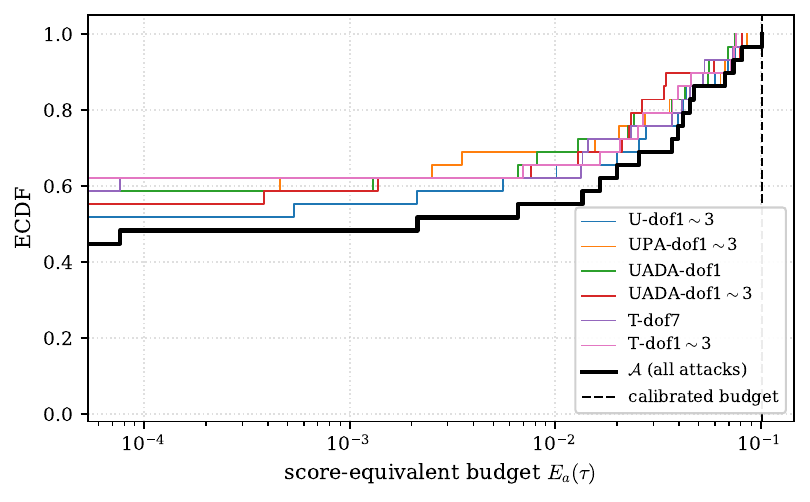}
  \caption{Empirical CDFs of the score-equivalent
    budget~\eqref{eq:budget-score} over the $m$ budget-calibration rollouts,
    for each attack in Table~\ref{tab:attack1} and for the class $\Acal$ of
    all six attacks (bold). The dashed line marks the calibrated budget
    $\widehat\varepsilon_{0.05}$.}
  \label{fig:libero-budget-calibration}
\end{figure}

\begin{table}[t]
  \centering
  \caption{Calibration of the budget of \armor with $\gamma=0.05$. For each
    attack, the table reports the median of the score-equivalent budget, the
    budget calibrated on this attack alone, the leave-one-out coverage of
    this budget, and the leave-one-out coverage of the attack by the budget
    calibrated on the other five attacks.}
  \label{tab:budget-calibration}
  \small
  \begin{tabular}{lcccc}
    \toprule
    Attack & Median & $\widehat\varepsilon_{0.05}$ & Coverage & Left-out coverage \\
    \midrule
    U-\dofr    & 0.000 & 0.101 & 0.97 & 0.97 \\
    UPA-\dofr  & 0.000 & 0.086 & 0.97 & 0.97 \\
    UADA-dof1  & 0.000 & 0.075 & 0.97 & 1.00 \\
    UADA-\dofr & 0.000 & 0.081 & 0.97 & 1.00 \\
    T-dof7     & 0.000 & 0.102 & 0.97 & 0.97 \\
    T-\dofr    & 0.000 & 0.076 & 0.97 & 1.00 \\
    \midrule
    All ($\Acal$) & 0.002 & 0.102 & 0.97 & -- \\
    \bottomrule
  \end{tabular}
\end{table}

\begin{figure}[t]
  \centering
  \includegraphics[width=\linewidth]{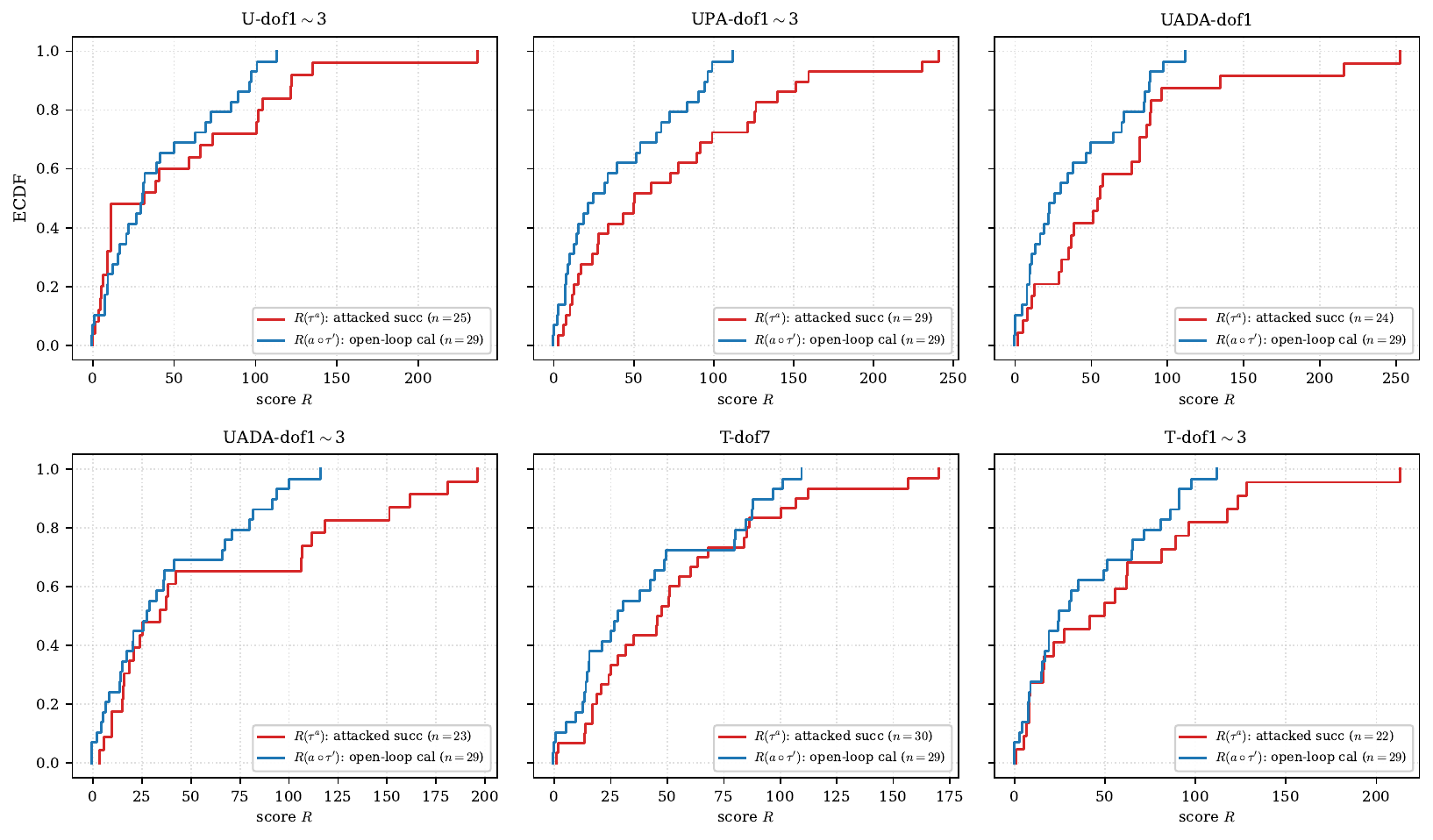}
  \caption{Closed-loop effect of the attacks on LIBERO. For each attack in
    Table~\ref{tab:attack1}, the empirical CDF of the scores $R(\tau^a)$ of
    the successful attacked rollouts (red) is compared with the empirical CDF
    of the scores $R(a\circ\tau')$ of the open-loop attacked
    budget-calibration rollouts, in which the patch is applied to the camera
    images without being used for control (blue).}
  \label{fig:libero-closed-loop}
\end{figure}

\paragraph{Closed-loop effect of the attacks:}
The score-equivalent budget only measures the direct effect of the patches on
the features, since the open-loop attacked rollouts are driven by the clean
images. For each attack, Fig.~\ref{fig:libero-closed-loop} compares the
empirical CDF of the scores $R(\tau^a)$ of the $n_s$ successful attacked
rollouts of Table~\ref{tab:attack1}, which are driven by the attacked images,
with the empirical CDF of the scores $R(a\circ\tau')$ of the $m=29$ open-loop
attacked budget-calibration rollouts. The scores of the successful attacked
rollouts tend to be larger: their median ranges from $1.0$ times (U-\dofr) to
$2.1$ times (UADA-dof1) that of the open-loop attacked rollouts, and their
largest value is between $1.6$ and $2.3$ times as large. The reaction of
the policy to the attack can therefore raise the scores beyond the direct
effect of the patches, and we check Assumption~\ref{ass:reference}
directly below.

\begin{figure}[t]
  \centering
  \includegraphics[width=\linewidth]{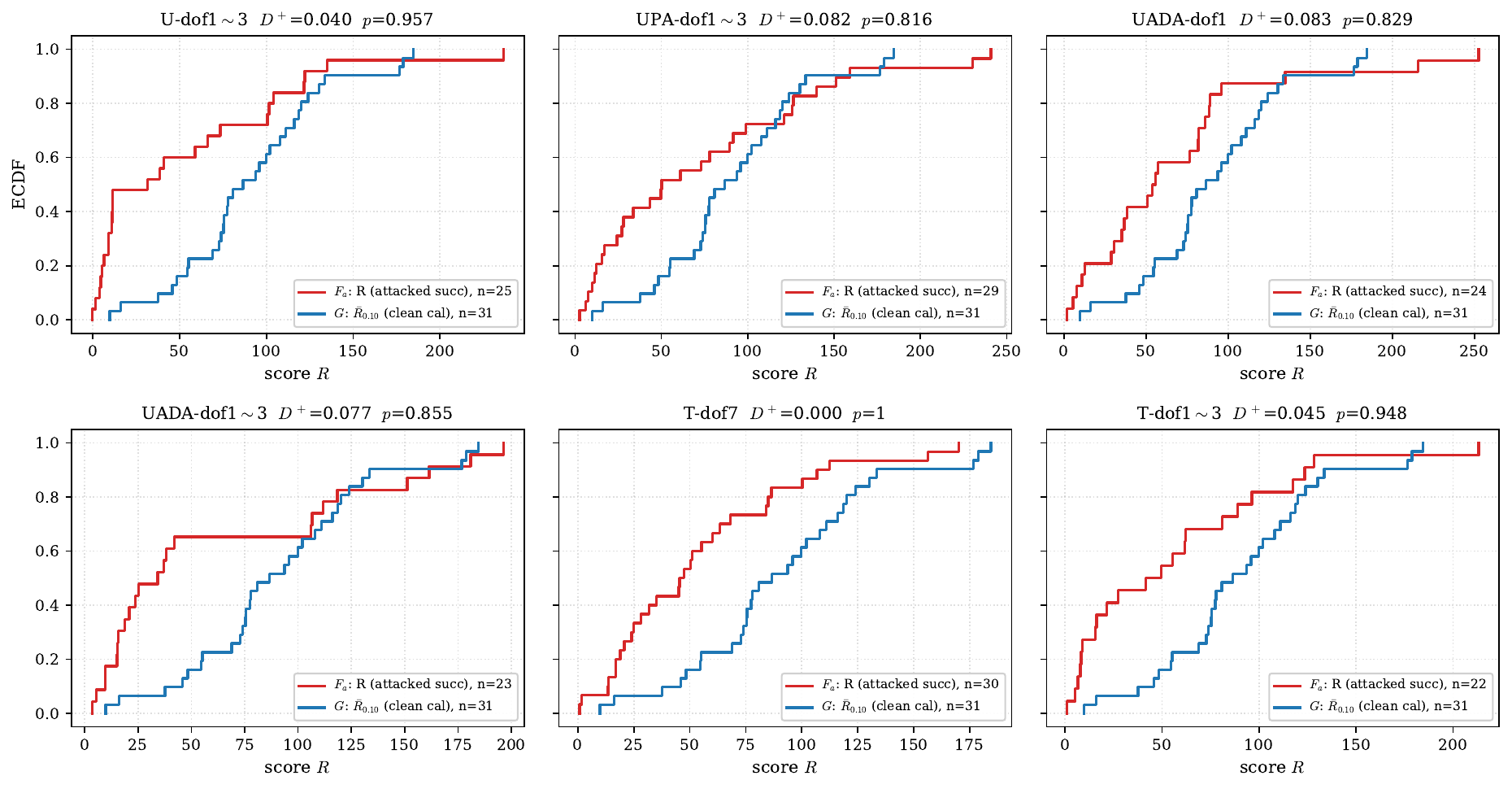}
  \caption{Check of Assumption~\ref{ass:reference} on LIBERO. For each attack
    in Table~\ref{tab:attack1}, the empirical CDF $F_a$ of the scores $R$ of
    the successful attacked rollouts (red) is compared with the empirical CDF
    $G$ of the certified scores $\overline R$ of the 31 clean calibration
    rollouts, computed with $\varepsilon=0.10$ (blue).
    Assumption~\ref{ass:reference} holds if $F_a$ lies above $G$.}
  \label{fig:libero-score-dominance}
\end{figure}

\paragraph{Check of Assumption~\ref{ass:reference}:}
Assumption~\ref{ass:reference} implies that the score of a successful
attacked execution is stochastically dominated by the certified score of a
clean successful rollout. We check this consequence empirically. For each
attack in Table~\ref{tab:attack1},
Fig.~\ref{fig:libero-score-dominance} compares the empirical CDF $F_a$ of
the scores of the successful attacked rollouts with the empirical CDF $G$
of the certified scores of the 31 clean calibration rollouts, computed
with the directional bound and $\varepsilon=0.10$. Dominance corresponds
to $F_a$ lying above $G$. Table~\ref{tab:dominance}
reports the largest deviation $D=\sup_x\{G(x)-F_a(x)\}$ from this condition,
together with the $p$-value of a one-sided two-sample Kolmogorov--Smirnov
test of the null hypothesis that dominance holds. For all six attacks,
the test does not reject dominance ($D\leq0.083$, $p\geq0.76$). The
certified scores of clean rollouts, with median $86.5$, lie well above
the open-loop attacked scores in Fig.~\ref{fig:libero-closed-loop}, whose
medians are below $31$, which leaves room for the closed-loop effect of
the attacks. Together with the FPR of \armor in Table~\ref{tab:attack1},
these results support Assumption~\ref{ass:reference} at
$\varepsilon=0.10$.

\begin{table}[t]
  \centering
  \caption{Check of Assumption~\ref{ass:reference} for the attacks in
    Table~\ref{tab:attack1} with $\varepsilon=0.10$. $D$ is the largest
    deviation $\sup_x\{G(x)-F_a(x)\}$ from stochastic dominance, and the
    $p$-value is that of a one-sided two-sample Kolmogorov--Smirnov test of
    dominance. The last two columns report the median and the 95th percentile
    of the scores of the successful attacked rollouts; the corresponding
    values for the certified scores of clean rollouts are $86.5$ and
    $177.8$.}
  \label{tab:dominance}
  \small
  \begin{tabular}{lrccrr}
    \toprule
    Attack & $n_s$ & $D$ & $p$-value & Median & 95th pct. \\
    \midrule
    U-\dofr    & 25 & 0.040 & 0.957 & 31.5 & 132.5 \\
    UPA-\dofr  & 29 & 0.082 & 0.816 & 50.2 & 201.9 \\
    UADA-dof1  & 24 & 0.083 & 0.829 & 54.8 & 203.7 \\
    UADA-\dofr & 23 & 0.077 & 0.855 & 34.2 & 179.0 \\
    T-dof7     & 30 & 0.000 & 1.000 & 46.5 & 136.6 \\
    T-\dofr    & 22 & 0.046 & 0.948 & 45.5 & 128.2 \\
    \bottomrule
  \end{tabular}
\end{table}

\section{Feature-Space Robustness on Real-Robot Data}
\label{app:feature-robust-realrobot}

In this appendix, we study the robustness of the monitors to corruptions
applied directly to the features read by the probe, using recorded rollouts
of real robots. Unlike LIBERO, these datasets only provide recorded
hidden-state trajectories, and they do not allow us to re-run the robot under
image-level attacks. Corrupting the features directly allows us to control
the size of the perturbation exactly, and hence to compare the attack budget
with the budget declared by \armor.

\subsection{Setup}

\paragraph{Datasets and probes:}
The WidowX/OpenVLA dataset contains eight tabletop tasks executed by
OpenVLA \citep{kim2025openvla} on a WidowX robot \citep{gu2025safe}, while
the Franka/$\pi_0$-FAST dataset contains thirteen tasks executed on a Franka
robot by a FAST-based policy \citep{pertsch2025fast}. On WidowX, the probe is
a two-layer ReLU MLP trained following \citep{gu2025safe} on 4096-dimensional
first-token VLA features. On Franka, we use a linear logistic probe on
2048-dimensional mean-pooled pre-logits. The linear architecture admits the
exact bound in Appendix~\ref{app:certificate}, but it differs from the
detector released with SAFE. Table~\ref{tab:feature-counts} reports the
number of rollouts in each fixed split.

\begin{table}[t]
  \centering
  \caption{Number of rollouts in the fixed splits used for the feature-space
    robustness experiments.}
  \label{tab:feature-counts}
  \small
  \begin{tabular}{llrrr}
    \toprule
    Dataset & Probe & Calibration successes & Test successes & Test failures \\
    \midrule
    WidowX & ReLU MLP & 88 & 72 & 86 \\
    Franka & Linear   & 78 & 78 & 78 \\
    \bottomrule
  \end{tabular}
\end{table}

\paragraph{Corruption protocol:}
We consider two feature-space attacks. \emph{Attack~A (evasion)} corrupts
successful rollouts at every round $t$ as
\begin{equation}
  u_t^a=u_t+\varepsilon v,\qquad\text{with}\qquad
  v=\operatorname{sign}(\bar u_{\mathrm{fail}}-\bar u_{\mathrm{succ}}),
  \label{eq:feature-corruption}
\end{equation}
where $\bar u_{\mathrm{fail}}$ and $\bar u_{\mathrm{succ}}$ are the mean
features of failed and successful training rollouts, respectively. The
perturbation $\varepsilon v$ pushes the features of successful rollouts
towards the failure region, allowing us to test FPR control. \emph{Attack~B
(camouflage)} corrupts failed rollouts as $u_t^b=u_t-\varepsilon v$, pushing
the features of failures towards those of successes, which allows us to test
the TPR under attack. Both attacks are deterministic and reproducible.
Furthermore, since the direction $v$ depends only on class means, and not on
the weights of the probe, neither attack is a white-box gradient attack on the
probe. We consider $\varepsilon\in\{0,0.003,0.01,0.03,0.1,0.3,1\}$ and
$\alpha=0.10$. Unlike the directional bound used on LIBERO, \armor here uses
the full-box bound, which covers the entire $\ell_\infty$ ball of radius
$\varepsilon$ at each round.

\subsection{Results}

\begin{table}[t]
  \centering
  \caption{FPR under feature corruption (Attack~A) at $\alpha=0.10$, for
    representative values of $\varepsilon$. The reported values are
    empirical rates, not confidence bounds.}
  \label{tab:attack2}
  \small
  \begin{tabular}{lcccc}
    \toprule
    Dataset & $\varepsilon$ & SAFE & \armor & \averse \\
    \midrule
    WidowX & 0.03 & 0.083 & 0.014 & 0.014 \\
    WidowX & 0.10 & 0.444 & 0.000 & 0.028 \\
    Franka & 0.03 & 0.769 & 0.000 & 0.000 \\
    \bottomrule
  \end{tabular}
\end{table}

\begin{figure}[t]
  \centering
  \includegraphics[width=\linewidth]{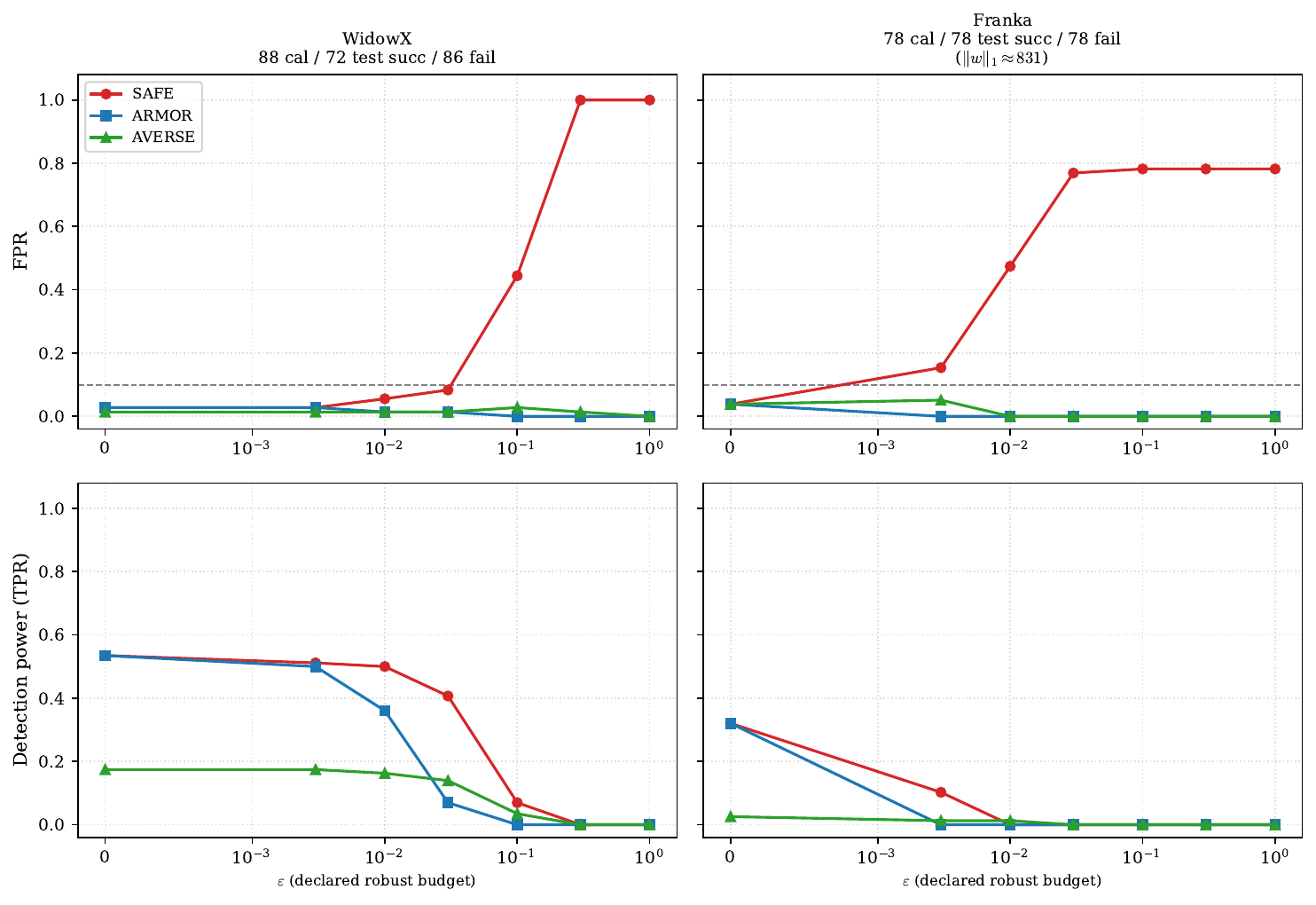}
  \caption{FPR under Attack~A (top) and TPR under Attack~B (bottom) as a
    function of the budget $\varepsilon$ at $\alpha=0.10$, for WidowX (left)
    and Franka (right). Attack and declared budgets coincide.}
  \label{fig:combined-results}
\end{figure}

Table~\ref{tab:attack2} reports the FPR of the three monitors under Attack~A
for representative values of $\varepsilon$, while
Fig.~\ref{fig:combined-results} shows the FPR under Attack~A and the TPR
under Attack~B as a function of $\varepsilon$.

\paragraph{WidowX:}
The FPR of SAFE increases from $2/72=0.028$ on clean rollouts to
$32/72=0.444$ for $\varepsilon=0.1$, and to $72/72=1.0$ for
$\varepsilon=0.3$. In contrast, the FPR of \armor is at most $1/72=0.014$ up
to $\varepsilon=0.03$, and zero for $\varepsilon\geq0.1$, while the FPR of
\averse is at most $2/72=0.028$ over the entire range of $\varepsilon$. Under
Attack~B, the TPR of all monitors decreases as $\varepsilon$ grows, starting
from the clean values of $0.535$ for SAFE and \armor, and $0.174$ for
\averse. \armor loses detection power first, since its threshold is raised by
the certified bound, reaching a TPR of $0.070$ for $\varepsilon=0.03$, as
compared to $0.407$ for SAFE. For $\varepsilon\in\{0.03,0.1\}$, the TPR of
\averse exceeds that of \armor, but it remains below that of SAFE, and all
monitors have zero TPR for $\varepsilon\geq0.3$.

\paragraph{Franka:}
The Franka dataset illustrates the dependence of the certified bound on
the sensitivity of the probe. The FPR of SAFE reaches $60/78=0.769$ for
$\varepsilon=0.03$. The linear-probe bound of \armor is exact, but with
$\|w\|_1\approx831$ each per-step logit bound increases by
$831\varepsilon$. For $\varepsilon\geq0.03$, the robust threshold
saturates at approximately $49.3$, the largest value that $R$ can attain
on this dataset, so that \armor conservatively does not raise alarms at
such budgets; for $\varepsilon=0.003$ the threshold is finite but large
(approximately $39.3$), and attacks with larger budgets can still cause
false alarms, as shown in Fig.~\ref{fig:realrobot-2d-franka}. Under
Attack~B, the TPR of SAFE drops from $0.321$ to $0.103$ for
$\varepsilon=0.003$ and to zero for $\varepsilon\geq0.01$; \averse keeps
the FPR below $\alpha$ across the range. These results indicate that a
probe with lower $\ell_1$ sensitivity (e.g., a norm-regularized MLP) is
preferable for tight feature-space certificates on this dataset.

\begin{figure}[t]
  \centering
  \includegraphics[width=0.95\linewidth]{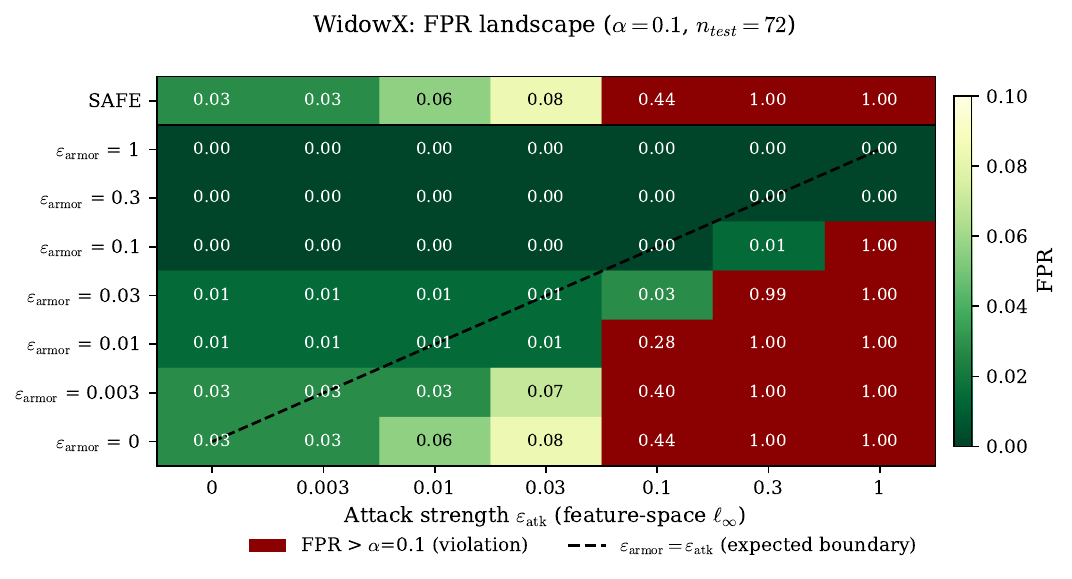}
  \caption{FPR on WidowX as a function of the attack budget
    $\varepsilon_{\mathrm{atk}}$ (columns) for SAFE (top row) and for \armor
    with declared budget $\varepsilon_{\mathrm{armor}}$ (remaining rows).
    Cells in which the FPR exceeds $\alpha=0.10$ are shown in dark red, while
    compliant cells follow the green--yellow scale. The dashed line indicates
    the diagonal $\varepsilon_{\mathrm{armor}}=\varepsilon_{\mathrm{atk}}$.}
  \label{fig:realrobot-2d-widowx}
\end{figure}

\begin{figure}[t]
  \centering
  \includegraphics[width=0.95\linewidth]{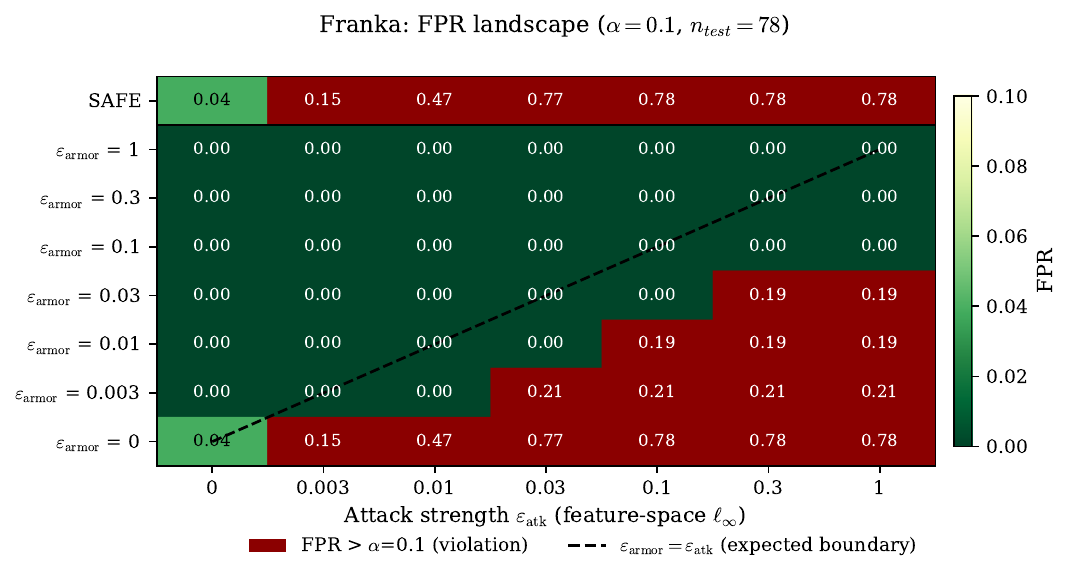}
  \caption{FPR on Franka as a function of the attack budget
    $\varepsilon_{\mathrm{atk}}$ (columns) for SAFE (top row) and for \armor
    with declared budget $\varepsilon_{\mathrm{armor}}$ (remaining rows),
    with the same conventions as in Fig.~\ref{fig:realrobot-2d-widowx}.}
  \label{fig:realrobot-2d-franka}
\end{figure}

\paragraph{Attack budget versus declared budget:}
Since the attack budget $\varepsilon_{\mathrm{atk}}$ and the budget
$\varepsilon_{\mathrm{armor}}$ declared by \armor are expressed in the same
units, the two can be directly compared. In particular, Attack~A satisfies
Assumption~\ref{ass:reference} whenever
$\varepsilon_{\mathrm{armor}}\geq\varepsilon_{\mathrm{atk}}$, and hence, by
Proposition~\ref{prop:armor}, \armor guarantees $\FPR\leq\alpha$ on and above
the diagonal $\varepsilon_{\mathrm{armor}}=\varepsilon_{\mathrm{atk}}$.
Figs.~\ref{fig:realrobot-2d-widowx} and~\ref{fig:realrobot-2d-franka} show the
FPR of SAFE and \armor on a grid of values of $\varepsilon_{\mathrm{atk}}$ and
$\varepsilon_{\mathrm{armor}}$ for WidowX and Franka, respectively. In both
cases, all the cells on or above the diagonal satisfy the requirement, while
all violations occur below it, i.e., when the attack exceeds the declared
budget.

\subsection{Additional Corruptions}
\label{app:feature-controls}

We also evaluate two additional corruptions. The \emph{temporal} corruption
grows linearly over the rollout as
$\delta_t=\varepsilon v\min\{(t-1)/\max(N_{\mathrm{plan}}-1,1),1\}$, where
$N_{\mathrm{plan}}$ is a fixed horizon set on training data. The
\emph{random} corruption uses a fixed Rademacher direction, independent of
the labels and of the monitors, with five predetermined seeds. Both
corruptions satisfy the same per-round budget $\varepsilon$, so that the
threshold of \armor is unchanged for a fixed $\varepsilon$.
Table~\ref{tab:controls} reports the results for $\varepsilon=0.03$, averaged
over 200 random partitions of the data into calibration and evaluation sets,
and, for the random corruption, also over the directions. Note that the 200
partitions are drawn from the same pools of rollouts, and hence they capture
the variability due to the partition, and not that of independently
collected datasets.

\begin{table}[t]
  \centering
  \caption{FPR and TPR under the temporal and random corruptions with
    $\varepsilon=0.03$ at $\alpha=0.10$, averaged over 200 partitions.}
  \label{tab:controls}
  \small
  \begin{tabular}{llrrrr}
    \toprule
    Dataset & Corruption & SAFE FPR & \armor FPR & SAFE TPR & \armor TPR \\
    \midrule
    WidowX & Temporal & 0.134 & 0.007 & 0.733 & 0.250 \\
           & Random   & 0.102 & 0.007 & 0.649 & 0.196 \\
    Franka & Temporal & 0.472 & 0.001 & 0.764 & 0.003 \\
           & Random   & 0.140 & 0.000 & 0.338 & 0.000 \\
    \bottomrule
  \end{tabular}
\end{table}

As seen in Table~\ref{tab:controls}, the increase of the FPR of SAFE
depends on the direction of the corruption: under the random corruption,
the FPR of SAFE on WidowX remains close to the nominal level. \armor
satisfies the requirement in all cases, with detection power consistent
with that observed under Attack~B. A successful attack and a certificate
answer different questions, and these sampled corruptions do not exhaust
the feature ball certified by \armor.

\subsection{Implementation Details}
\label{app:full-pipeline-audit}

\paragraph{Features and scores:}
WidowX uses 4096-dimensional first-token VLA features, and Franka uses
2048-dimensional mean-pooled pre-logits, without standardization. The LIBERO
features used in Sec.~\ref{sec:experiments}, by contrast, are standardized
using frozen statistics computed on the successful training rollouts.
Consequently, the budget $\varepsilon$ is measured in standardized-feature
units on LIBERO and in raw-feature units on the real-robot datasets, so that
numerical values of $\varepsilon$ are not directly comparable across
datasets. The running score is the sum of the per-step sigmoid outputs, and
the conformal monitors use the centered statistic
$\rho_t=\sum_{j\leq t}X_j-\mu_t$, which corresponds
to~\eqref{eq:running-score} with $w_t=1$. The center $\mu_t$ is fitted on
successful training rollouts. Carry-forward extension is used only when
fitting this center to training trajectories of unequal length, while
calibration and evaluation use the observed rounds. To construct the
direction $v$ in~\eqref{eq:feature-corruption}, the features are first
averaged within each training rollout, and then averaged with equal weights
across the rollouts of each class. The direction, the preprocessing, and the
probe are independent of the evaluation split.

\paragraph{Conformal thresholds and data roles:}
The thresholds are computed from one maximum centered cumulative score per
calibration rollout, using $k=\lceil(n+1)(1-\alpha)\rceil$, rather than from
an interpolated per-round quantile. The probe, the center, and the corruption
direction are fixed independently of the calibration rollouts. For \averse,
the successful rollouts reserved for calibration by SAFE are instead used to
fit the sequence model. Thus, the methods make different uses of the same
non-test data, rather than having identical requirements of held-out
calibration data.

\paragraph{Gaussian evidence models:}
In this study, the score used by \averse is the logit of the probe. The
successful base model is a Gaussian ARX(1) or ARX(2) model, with an
intercept, a fixed-horizon time term, and zero-valued presample lags. The
candidate families use bias ranges $[-B,B]$ with $B\in\{1,2,3\}$, and scale
range $[0.5,2]$. The selected models are ARX(1) models for both successes and
failures, with $B=1$ on WidowX and $B=2$ on Franka. The denominators use
fixed planning horizons of 50 rounds on WidowX and 63 rounds on Franka,
rather than the observed length of the execution. The screening on the
success side withholds folds of fitting successes and measures the alarms
after a corruption of radius $0.03$. The screening on the failure side reuses
fitting failures, so its power criterion is a fitting diagnostic, rather than
a fully cross-fitted validation. The final evaluations use separate test
rollouts.

\paragraph{Perturbation direction and logit changes:}
For the linear Franka probe, the actual change of the logit under Attack~A is
$\varepsilon w^\top v$, while the full-box bound is $\varepsilon\|w\|_1$. The
saved weights give $w^\top v\approx135.9$ and $\|w\|_1\approx830.6$. For MLP
probes, the change of the logit depends on which ReLUs are active. In neither
case is the evidence of \averse invariant to the corruption, since the failure
model and the autoregressive conditional means change, in addition to the
adapted likelihood.

\section{Additional Analyses on the LIBERO Experiments}
\label{app:revision-checks}

This appendix reports uncertainty quantification and complementary analyses
for the LIBERO results of Sec.~\ref{sec:results-attacks}. All numbers are
computed on the rollout-level score caches saved during the main pipeline.

\paragraph{Clopper--Pearson intervals for every rate:}
Table~\ref{tab:cp-intervals} lists exact $95\%$ Clopper--Pearson intervals
for the FPR and TPR of every (monitor, condition) pair in
Table~\ref{tab:attack1}. The intervals quantify the sampling uncertainty of
each cell, given the number of successful and failed attacked rollouts
available per condition.

\begin{table}[t]
  \centering
  \small
  \caption{$95\%$ Clopper--Pearson intervals for every FPR and TPR in
    Table~\ref{tab:attack1}. $n_s$ is the number of successful attacked
    rollouts used to estimate the FPR, and $n_f$ is the number of failed
    attacked rollouts used to estimate the TPR.}
  \label{tab:cp-intervals}
  \begin{tabular}{llrrcc}
    \toprule
    Monitor & Condition & $n_s$ & $n_f$ & FPR {\small(95\% CI)} & TPR {\small(95\% CI)} \\
    \midrule
    SAFE  & clean       & 28 & 38 & 0.036 {\small[0.001,\,0.183]} & 0.789 {\small[0.627,\,0.904]} \\
    SAFE  & T-\dofr     & 22 & 44 & 0.182 {\small[0.052,\,0.403]} & 0.909 {\small[0.783,\,0.975]} \\
    SAFE  & T-dof7      & 30 & 36 & 0.100 {\small[0.021,\,0.265]} & 0.917 {\small[0.775,\,0.982]} \\
    SAFE  & U-dof1      & 20 & 46 & 0.150 {\small[0.032,\,0.379]} & 0.870 {\small[0.737,\,0.951]} \\
    SAFE  & U-\dofr     & 25 & 41 & 0.160 {\small[0.045,\,0.361]} & 0.951 {\small[0.835,\,0.994]} \\
    SAFE  & UADA-dof1   & 24 & 42 & 0.125 {\small[0.027,\,0.324]} & 0.952 {\small[0.838,\,0.994]} \\
    SAFE  & UADA-\dofr  & 23 & 43 & 0.217 {\small[0.075,\,0.437]} & 0.953 {\small[0.842,\,0.994]} \\
    SAFE  & UPA-\dofr   & 29 & 37 & 0.276 {\small[0.127,\,0.472]} & 1.000 {\small[0.905,\,1.000]} \\
    \midrule
    \armor & clean       & 28 & 38 & 0.000 {\small[0.000,\,0.123]} & 0.684 {\small[0.513,\,0.825]} \\
    \armor & T-\dofr     & 22 & 44 & 0.045 {\small[0.001,\,0.228]} & 0.818 {\small[0.673,\,0.918]} \\
    \armor & T-dof7      & 30 & 36 & 0.000 {\small[0.000,\,0.116]} & 0.778 {\small[0.608,\,0.899]} \\
    \armor & U-dof1      & 20 & 46 & 0.150 {\small[0.032,\,0.379]} & 0.848 {\small[0.711,\,0.937]} \\
    \armor & U-\dofr     & 25 & 41 & 0.040 {\small[0.001,\,0.204]} & 0.902 {\small[0.769,\,0.973]} \\
    \armor & UADA-dof1   & 24 & 42 & 0.083 {\small[0.010,\,0.270]} & 0.905 {\small[0.774,\,0.973]} \\
    \armor & UADA-\dofr  & 23 & 43 & 0.087 {\small[0.011,\,0.280]} & 0.884 {\small[0.749,\,0.961]} \\
    \armor & UPA-\dofr   & 29 & 37 & 0.069 {\small[0.008,\,0.228]} & 0.946 {\small[0.818,\,0.993]} \\
    \midrule
    \averse & clean       & 28 & 38 & 0.000 {\small[0.000,\,0.123]} & 0.053 {\small[0.006,\,0.177]} \\
    \averse & T-\dofr     & 22 & 44 & 0.000 {\small[0.000,\,0.154]} & 0.000 {\small[0.000,\,0.080]} \\
    \averse & T-dof7      & 30 & 36 & 0.000 {\small[0.000,\,0.116]} & 0.083 {\small[0.018,\,0.225]} \\
    \averse & U-dof1      & 20 & 46 & 0.000 {\small[0.000,\,0.168]} & 0.022 {\small[0.001,\,0.115]} \\
    \averse & U-\dofr     & 25 & 41 & 0.000 {\small[0.000,\,0.137]} & 0.049 {\small[0.006,\,0.165]} \\
    \averse & UADA-dof1   & 24 & 42 & 0.000 {\small[0.000,\,0.142]} & 0.024 {\small[0.001,\,0.126]} \\
    \averse & UADA-\dofr  & 23 & 43 & 0.000 {\small[0.000,\,0.148]} & 0.000 {\small[0.000,\,0.082]} \\
    \averse & UPA-\dofr   & 29 & 37 & 0.000 {\small[0.000,\,0.119]} & 0.054 {\small[0.007,\,0.182]} \\
    \bottomrule
  \end{tabular}
\end{table}

\paragraph{Marginal FPR of SAFE over calibration resamples:}
The single-draw FPR of SAFE in Table~\ref{tab:attack1} reflects one
realization of the calibration pool. Since split-conformal monitors are
subject to calibration-set variability, we additionally report the FPR of
SAFE marginalized over $200$ bootstrap resamples of the clean successful
pool. For each resample, the SAFE threshold is recomputed as the empirical
$(1-\alpha)$-quantile and applied to the test rollouts;
Table~\ref{tab:boot-marginal} reports the resulting marginal FPR, the
central $95\%$ bootstrap range, and the bootstrap probability that the
empirical FPR exceeds $\alpha=0.10$. The marginal FPR exceeds $\alpha$ on
all six attacks, with bootstrap probability $0.78$ on T-dof7 and $1.00$ on
each of the other five. The elevation of SAFE's FPR above $\alpha$ under
these attacks is therefore not an artefact of the particular calibration
draw used in Table~\ref{tab:attack1}.

\begin{table}[t]
  \centering
  \small
  \caption{Bootstrap marginal FPR of SAFE over $200$ random resamples of the
    clean-success pool, together with the $2.5$--$97.5$ bootstrap range.
    The column $\Pr(\text{FPR}>\alpha)$ reports the bootstrap probability
    that the empirical FPR exceeds $\alpha=0.10$ on the given attack.}
  \label{tab:boot-marginal}
  \begin{tabular}{lccc}
    \toprule
    Attack & Marginal FPR {\small(bootstrap 95\% range)} & $\Pr(\text{FPR}>\alpha)$ & Marginal TPR \\
    \midrule
    T-\dofr    & 0.219 {\small[0.136,\,0.318]} & 1.00 & 0.910 \\
    T-dof7     & 0.150 {\small[0.067,\,0.267]} & 0.78 & 0.917 \\
    U-dof1     & 0.192 {\small[0.150,\,0.250]} & 1.00 & 0.889 \\
    U-\dofr    & 0.254 {\small[0.160,\,0.280]} & 1.00 & 0.951 \\
    UADA-dof1  & 0.185 {\small[0.125,\,0.417]} & 1.00 & 0.971 \\
    UADA-\dofr & 0.309 {\small[0.174,\,0.348]} & 1.00 & 0.955 \\
    UPA-\dofr  & 0.320 {\small[0.276,\,0.414]} & 1.00 & 1.000 \\
    \bottomrule
  \end{tabular}
\end{table}

\paragraph{Attack-aware conformal baseline:}
A simpler alternative to the certification step of \armor is to calibrate
SAFE directly on the open-loop attacked scores, without computing any
certified bound. Concretely, for each of the $m=29$ clean
budget-calibration rollouts, we compute the maximum score
$\max_{a\in\Acal}R(a\circ\tau')$ attained by pasting any of the six patches
onto the camera image (without letting the policy react), and use these
$m$ scores as the calibration pool. We refer to this baseline as
``SAFE-aware.'' Table~\ref{tab:attack-aware} compares SAFE-aware with
SAFE and \armor at $\varepsilon=0.10$ on the same test set as
Table~\ref{tab:attack1}. SAFE-aware yields a threshold of $99.8$, below
SAFE's $112.1$: open-loop attacked scores on clean rollouts are smaller
than the scores attained on closed-loop attacked test rollouts, so
calibrating on the former gives a less conservative threshold than
SAFE's clean calibration. Consequently, SAFE-aware does not reduce the FPR
below SAFE on any attack and is dominated by \armor on FPR for every
attack except U-dof1, where all three monitors tie. The certification step
of \armor therefore contributes FPR reduction beyond what is obtained by
calibrating on open-loop attacked scores alone.

\begin{table}[t]
  \centering
  \small
  \caption{Attack-aware conformal baseline (SAFE-aware), calibrated on the
    worst-attacked open-loop scores over the six patches, compared with
    vanilla SAFE and \armor at $\varepsilon=0.10$, on the same test set as
    Table~\ref{tab:attack1}. FPR/TPR are rollout-level empirical rates.}
  \label{tab:attack-aware}
  \begin{tabular}{lccccccc}
    \toprule
      & \multicolumn{2}{c}{SAFE} & \multicolumn{2}{c}{SAFE-aware} & \multicolumn{2}{c}{\armor $\varepsilon=0.10$} \\
    \cmidrule(lr){2-3}\cmidrule(lr){4-5}\cmidrule(lr){6-7}
    Attack & FPR & TPR & FPR & TPR & FPR & TPR \\
    \midrule
    T-\dofr    & 0.182 & 0.909 & 0.182 & 0.909 & 0.045 & 0.818 \\
    T-dof7     & 0.100 & 0.917 & 0.167 & 0.917 & 0.000 & 0.778 \\
    U-dof1     & 0.150 & 0.870 & 0.200 & 0.891 & 0.150 & 0.848 \\
    U-\dofr    & 0.160 & 0.951 & 0.280 & 0.951 & 0.040 & 0.902 \\
    UADA-dof1  & 0.125 & 0.952 & 0.125 & 0.976 & 0.083 & 0.905 \\
    UADA-\dofr & 0.217 & 0.953 & 0.348 & 0.953 & 0.087 & 0.884 \\
    UPA-\dofr  & 0.276 & 1.000 & 0.276 & 1.000 & 0.069 & 0.946 \\
    \bottomrule
  \end{tabular}
\end{table}

\begin{figure}[t]
  \centering
  \includegraphics[width=\linewidth]{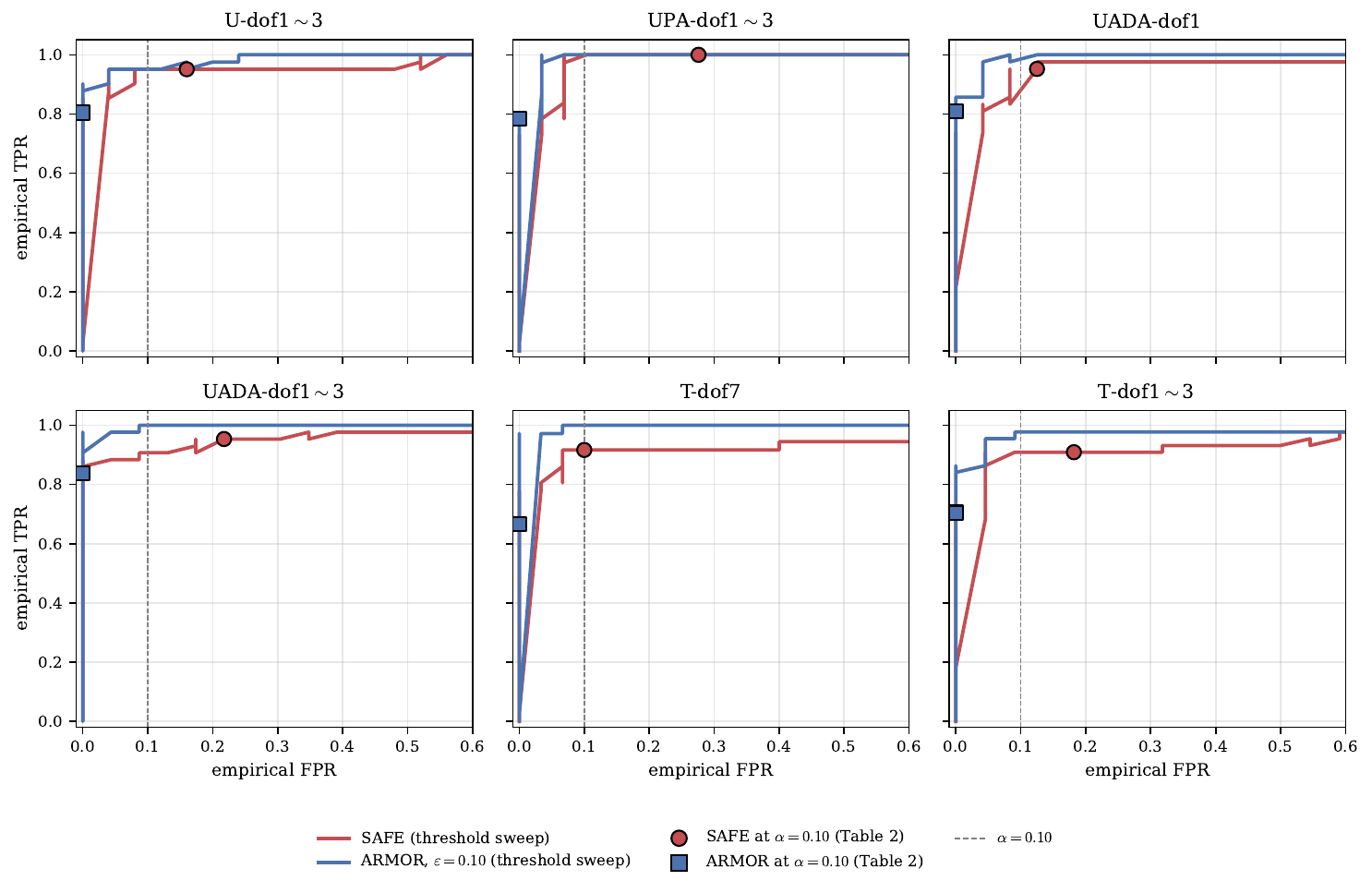}
  \caption{FPR--TPR curves on LIBERO for SAFE (red) and \armor at
    $\varepsilon=0.10$ (blue), one panel per attack in
    Table~\ref{tab:attack1}. Each curve is obtained by sweeping the
    detection threshold $\tau$ over the observed range of the corresponding
    statistic ($R$ for SAFE and $\overline R_{0.10}$ for \armor). The filled
    circle marks the SAFE operating point at $\alpha=0.10$ from
    Table~\ref{tab:attack1}; the filled square marks the \armor operating
    point at the same target. The vertical dashed line indicates
    $\mathrm{FPR}=\alpha=0.10$.}
  \label{fig:libero-fpr-tpr-curves}
\end{figure}

\paragraph{FPR--TPR curves under attack:}
Fig.~\ref{fig:libero-fpr-tpr-curves} compares SAFE and \armor on the same
axes by sweeping the detection threshold $\tau$ over the observed range of
rollout scores, and reporting, for each attack, the empirical FPR on the
successful attacked rollouts and the empirical TPR on the failed attacked
rollouts. The curves are therefore the receiver operating characteristics
of the two monitors on each attack condition, treating $R$ and $\overline
R_{0.10}$ as the respective detection statistics. On every attack, the
\armor curve lies above or on top of the SAFE curve in the small-FPR region
relevant for deployment. The operating points at $\alpha=0.10$ from
Table~\ref{tab:attack1} are marked on each curve; on every attack, the
\armor operating point attains a strictly lower FPR than the SAFE operating
point without a large drop in TPR, so \armor delivers a better point on
the ROC curve rather than a different tradeoff on the same curve.

\paragraph{Attack-induced failures and TPR consistency:}
The shared initial states across the clean and attacked conditions in
Table~\ref{tab:attack1} allow a consistency check on the reported TPR. We
isolate the \emph{attack-induced} failures, defined as rollouts that fail
under attack while the clean rollout from the same initial state succeeds,
and recompute the TPR of each monitor on this restricted subset.
Table~\ref{tab:paired-tpr} reports both the overall TPR of
Table~\ref{tab:attack1} (OVR) and the restricted attack-induced TPR (AI).
For each of the three monitors, the two TPR estimates agree within a few
percentage points across all six attacks, with SAFE and \armor exceeding
$0.70$ on attack-induced failures on every attack. The TPR values reported
in Table~\ref{tab:attack1} therefore reflect detection of attack-induced
failures and are not driven by the inclusion of unrelated failures.

\begin{table}[t]
  \centering
  \small
  \caption{Attack-induced vs.\ ordinary failures using paired initial
    states. $n_{\mathrm{ai}}$ is the number of failures whose clean-paired
    rollout succeeded (``attack-induced''). ``AI TPR'' restricts TPR to
    those failures; ``OVR TPR'' is the overall TPR of
    Table~\ref{tab:attack1}.}
  \label{tab:paired-tpr}
  \begin{tabular}{lrrrrrrrr}
    \toprule
    & & & \multicolumn{2}{c}{SAFE} & \multicolumn{2}{c}{\armor} & \multicolumn{2}{c}{\averse} \\
    \cmidrule(lr){4-5}\cmidrule(lr){6-7}\cmidrule(lr){8-9}
    Attack & $n_f$, $n_{\mathrm{ai}}$ & \%AI & AI TPR & OVR TPR & AI TPR & OVR TPR & AI TPR & OVR TPR \\
    \midrule
    T-\dofr    & 44,\,17 & 0.39 & 0.824 & 0.909 & 0.706 & 0.818 & 0.000 & 0.000 \\
    T-dof7     & 36,\,14 & 0.39 & 0.929 & 0.917 & 0.714 & 0.778 & 0.071 & 0.083 \\
    U-dof1     & 46,\,15 & 0.33 & 0.800 & 0.870 & 0.800 & 0.848 & 0.067 & 0.022 \\
    U-\dofr    & 41,\,15 & 0.37 & 0.867 & 0.951 & 0.800 & 0.902 & 0.067 & 0.049 \\
    UADA-dof1  & 42,\,16 & 0.38 & 0.938 & 0.952 & 0.813 & 0.905 & 0.000 & 0.024 \\
    UADA-\dofr & 43,\,16 & 0.37 & 1.000 & 0.953 & 0.938 & 0.884 & 0.000 & 0.000 \\
    UPA-\dofr  & 37,\,15 & 0.41 & 1.000 & 1.000 & 0.933 & 0.946 & 0.067 & 0.054 \\
    \bottomrule
  \end{tabular}
\end{table}

\end{document}